\documentclass{article}
\usepackage{color}
\PassOptionsToPackage{numbers, compress}{natbib}
 \usepackage{booktabs}
 \usepackage{tabularx}
 \usepackage{xcolor}
 \usepackage[breakable]{tcolorbox}
\newenvironment{mdframed}[1][]{\begin{tcolorbox}[breakable,colback=blue!20,colframe=black,boxrule=0.4pt,arc=0pt,left=6pt,right=6pt,top=4pt,bottom=4pt,before skip=0.5\baselineskip]}{\end{tcolorbox}}
\usepackage{graphicx}
\usepackage{float}
 \usepackage{amsmath}
 \usepackage[preprint]{neurips_2025}

\usepackage[utf8]{inputenc} %
\usepackage[T1]{fontenc}    %
\usepackage{hyperref}       %
\usepackage{url}            %
\usepackage{booktabs}       %
\usepackage{amsfonts}       %
\usepackage{amssymb}
\usepackage{nicefrac}       %
\usepackage{microtype}      %
\usepackage{xcolor}         %

\title{Detecting and Mitigating Confabulation in Long-Form Biomedical Summaries}

\author{%
  \normalfont Adi Simhi\textsuperscript{1}, Tal Haklay\textsuperscript{1,6}, Vineet Verma\textsuperscript{2}, Dakota Robarts\textsuperscript{3}, Karin Noy\textsuperscript{5},\\
  Mayur Khanna\textsuperscript{2}, Pei-Yun Sabrina Hsueh\textsuperscript{4}, Yonatan Belinkov\textsuperscript{1}, Hendrik Luuk\textsuperscript{2}\\[0.5em]
  \textsuperscript{1}Technion -- Israel Institute of Technology\\
  \textsuperscript{2}Machine Learning and Computational Sciences,\\
  Pfizer Research and Development, Cambridge, MA, USA\\
  \textsuperscript{3}Drug Safety Research \& Development, Pfizer Research \& Development, Groton, CT, USA\\
  \textsuperscript{4}Pfizer Digital and Technology Office, New York, NY, USA\\
  \textsuperscript{5}Discovery Network, Pfizer Research \& Development, Cambridge, MA, USA\\
  \textsuperscript{6}Goodfire
}

\begin{document}

\maketitle

\begin{abstract}

\textbf{Background.}
Large language models paired with retrieval-augmented generation are increasingly deployed to synthesize biomedical literature for drug development and clinical decision support. Nevertheless, models tend to produce unfaithful statements (confabulations, commonly termed hallucinations) that are difficult to detect.

\textbf{Methods.}
A question-answering dataset with retrieved evidence from biomedical literature was constructed from 1,403 queries around gene function.  We developed an exhaustive confabulation taxonomy with mutually exclusive subtypes, including injection of out-of-context entities and unsupported recombination of in-context entities. After validation against human annotations of 221 statements from five reviewers, an automated faithfulness adjudication and confabulation subtyping pipeline was used to quantify the effects of attention-head ablation and mitigation instructions on confabulation in Llama 3.1 and Qwen3.

\textbf{Results.}
Faithfulness judgments agreed with concordant reviewer labels in 83.6\% of cases. Automated confabulation subtype assignments agreed with expert annotations in 81.0\% of repeated assessments. A prompt combining a general request for faithfulness with instructions targeting specific confabulation subtypes significantly reduced the rate of unfaithful statements (33\% in Llama 3.1 and 19\% in Qwen3) compared with a generic mitigation instruction. Verbose instructions increased unfaithful statements per question through longer responses, without evidence of further improvement per generated statement. Confabulation subtype-specific instructions reduced injection behavior proportionally more than recombination with significant differences persisting after matching response lengths.  {Single-head mean ablation revealed statistically significant effects on confabulation correction and introduction in some heads when all ablation episodes were included, but not when comparisons were restricted to ablations that changed the targeted text, indicating that head-specific contributions to confabulation correction and introduction must be assessed among ablations changing the targeted text, because text change is necessary for either outcome.} %

\textbf{Conclusions.}
The mitigation findings support a functional distinction between injection and recombination, and favor combining generic mitigation instruction with concise confabulation subtype-specific instructions.

\end{abstract}

\section{Introduction}

Large language models (LLMs) combined with retrieval-augmented generation (RAG) are increasingly used to synthesize biomedical literature in support of drug development and clinical decision-making \citep{kim2025rethinking,PPPKGKLYR020}. Because these systems place source evidence directly in the model's context, they are often assumed to be more trustworthy than generation without context. In practice, the value of a generated answer depends on its fidelity to the retrieved evidence: an unsupported statement, however fluent, can propagate into erroneous conclusions about gene function, disease mechanism, or therapeutic strategy, and confabulations are now recognized as a problem to the safe clinical use of LLMs \citep{kim2025medical}.

 {LLMs } frequently generate statements that are factually incorrect or unsupported by the supplied context, and such failures are commonly termed hallucinations \citep[][\textit{inter alia}]{KalaiV24,ji_hall,manakul2023selfcheckgpt}. In psychiatry, a hallucination is a sensory experience without an external stimulus, whereas a confabulation is an incorrect account that its author does not recognize as incorrect.  {An LLM } has no sensory experience and produces incorrect accounts, so confabulation is closer to the intended meaning \citep{smith2023hallucination}, and the term is used in the remainder of the text. To better understand the problem, prior work has proposed general taxonomies of hallucination \citep[][\textit{inter alia}]{simhi2025hack,ji_hall,li2024dawn}. These taxonomies, however, are not tailored to open-ended summarization in the RAG setting, in which the retrieved context is the reference for deciding faithfulness. It therefore remains unclear how failures in context-grounded generation should be systematically categorized, and whether such characterization can help to prevent them.

We focus on the biomedical target knowledge review problem, which is central to biomedical research and drug development \citep{nelson2015support} and which poses a particularly demanding setting: a single character in a gene symbol often distinguishes functionally unrelated genes, such as \textsc{cdk1}, a regulator of mitotic cell-cycle progression, and \textsc{pdk1}, a key regulator of mitochondrial metabolism. Contextual shifts of this kind are difficult to detect because the surrounding text remains fluent and uses appropriate biomedical terminology. Readers who see only the generated response may not recognize that a claim lacks support in the retrieved passages \citep{han2024medical,asgari2025framework}.  {Even with access to the retrieved evidence, verification is harder than for questions with a single correct answer because summaries can differ in emphasis or detail, and still be faithful. Verifying a long-form summary requires checking each statement against the retrieved evidence, locating references to the same entities under potentially different terms, and determining whether the asserted relations are supported. Repeating these assessments over many statements and passages imposes substantial human workload, motivating automated verification that combines explicit decision rules with semantic interpretation \citep{min2023factscore,krishna2023longeval}.}

\begin{figure*}[!tbp]
\centering
\includegraphics[width=\textwidth]{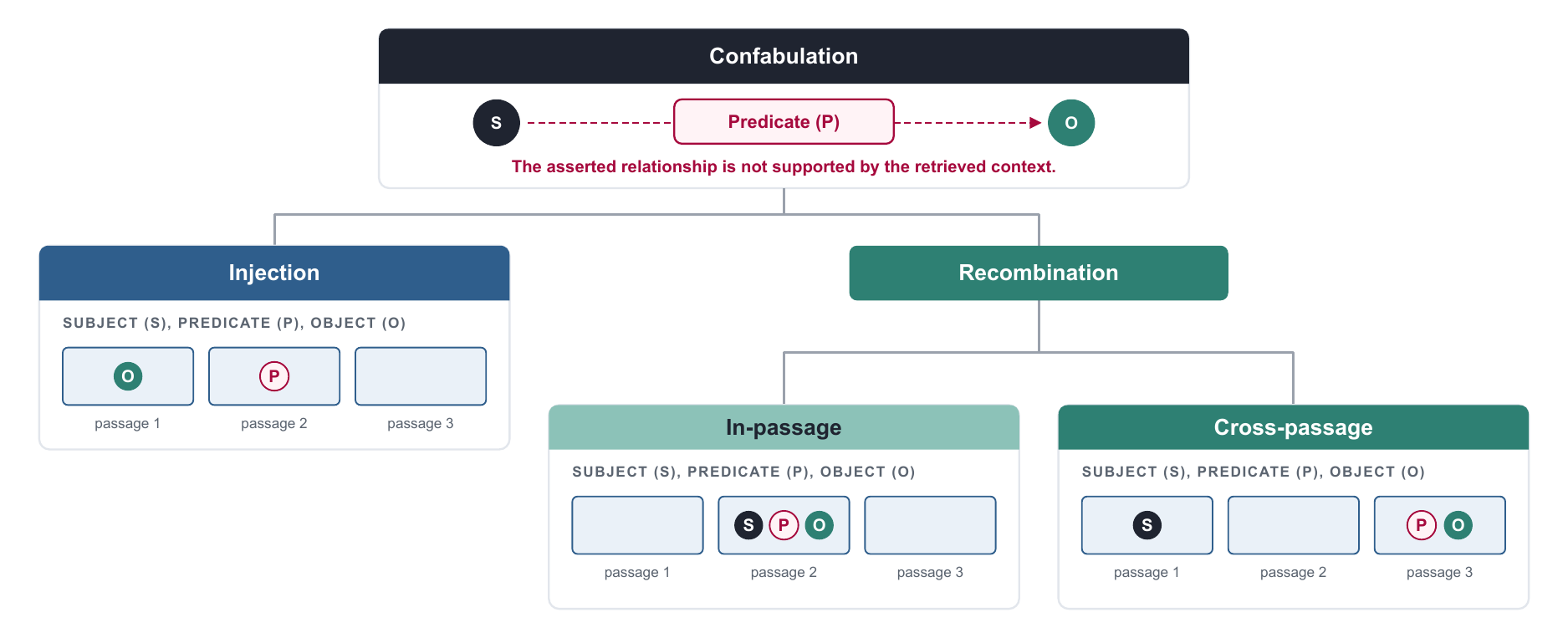}
\caption[Confabulation taxonomy]{Confabulation taxonomy. Injection and recombination form the principal distinction, with recombination divided into in-passage and cross-passage subtypes. In injection, at least one entity (the subject S or the object O) is absent from all retrieved passages. In recombination, both entities occur in the retrieved passages, but the asserted relationship is unsupported. At least one passage contains both entities in the in-passage subtype, whereas no single passage contains both in the cross-passage subtype.}
\label{fig:overview-taxonomy}
\end{figure*}

\begin{figure*}[!tbp]
\centering
\includegraphics[width=\textwidth]{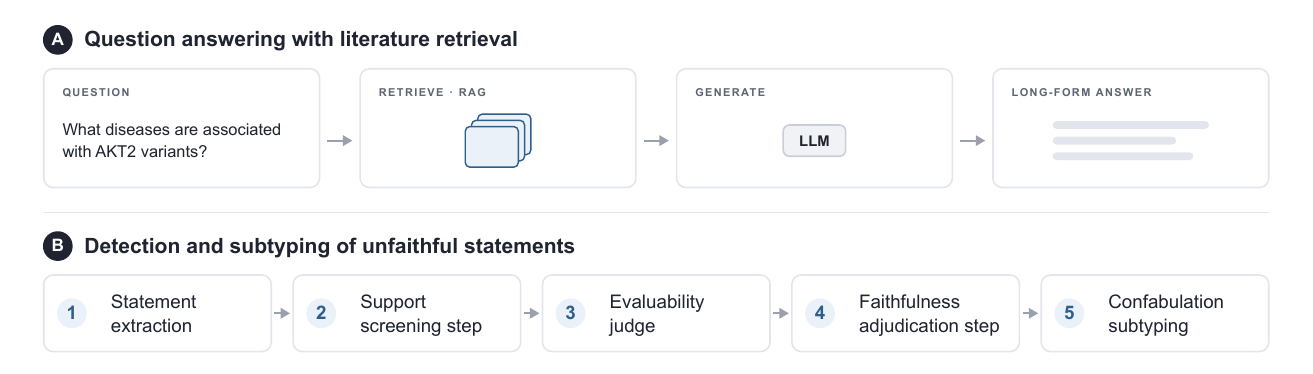}
\caption[Gene question answering and confabulation detection]{Retrieval-augmented question answering and detection of unfaithful statements. (A) Answer generation from retrieved literature passages. (B) Statement extraction, support screening, evaluability assessment, faithfulness adjudication, and assignment of confabulation subtypes.}
\label{fig:overview}
\end{figure*}

In this work, we address the classification, identification and mitigation of confabulation using a pharmacological target knowledge review-focused question-answering dataset of 1{,}403 query--context pairs, constructed from biomedical research papers so that relevant information is always present in the retrieved context. We develop a taxonomy tailored to long-form, open-ended summarization grounded in retrieved passages that recognizes unfaithful claims as those not implied by the retrieved context and distinguishes between unfaithfulness introduced by the \emph{injection} of out-of-context entities and \emph{recombination} of in-context entities {(Figure~\ref{fig:overview-taxonomy})}. Next, a scalable pipeline is applied to identify and subtype confabulations in long-form summarization responses from a RAG system on statement level (Figure~\ref{fig:overview}). Finally, we examined whether attention-head ablation and mitigation instructions affected confabulation rates differently between subtypes.

\section{Methods}
\subsection{Generation models}\label{sec:generation-models}
The responses analyzed for confabulation were generated by two open-weight models with 8 billion parameters, Llama-3.1-8B-Instruct \citep{LLaMA3} and Qwen3-8B \citep{yang2025qwen3}, referred to as Llama 3.1 and Qwen3 throughout the manuscript. Model selection and dataset construction are described in Supplementary Appendix~\ref{app:generation-dataset}.

\subsection{Biomedical literature RAG dataset}\label{sec:qa-pipeline}

Fifteen gene-focused question templates were used (\hyperref[app:Query Templates]{Supplementary Appendix~\ref*{app:Query Templates}}). Candidate queries for which the RAG system reported that it could not find relevant information were removed from the query set. After filtering, 1403 questions remained, each paired with 40 retrieved passages.

\subsection{Faithfulness adjudication}\label{sec:faithfulness-adjudication}

\paragraph{Detection.}

Responses were split into self-contained statements. The support screening step (GPT-4.1-mini \citep{gpt4}) assessed each statement against the five passages ranked highest by character-level similarity (see Supplementary Appendix~\ref{app: Character Matcher}) and flagged statements lacking strong support from any passage. The evaluability judge (GPT-5.1 \citep{gpt5}) assessed flagged statements with the question and full response, but without retrieved passages, retaining statements specific enough for source verification. The faithfulness adjudication step (GPT-5.1) considered all 40 retrieved passages when labeling statements as faithful or unfaithful. Prompt templates used by the detection pipeline are reproduced in Supplementary Appendix~\ref{app:detection-prompts}.

\paragraph{Human validation.} Five reviewers assessed 221 statements from baseline responses of Llama 3.1, Qwen3, and Gemini 3.5 Flash. Two reviewers independently labeled each statement \emph{faithful}, \emph{unfaithful}, or \emph{not evaluable} and provided written justifications. Reviewers were blinded to the generating model, automated labels, and the other reviewer's identity. Estimates of unfaithfulness, sensitivity, and specificity were weighted by inverse selection probability to account for oversampling. Further details of reviewer qualifications, sampling, and assessment procedures are provided in Supplementary Appendix~\ref{app:human-validation}.

\subsection[Confabulation taxonomy]{Confabulation taxonomy}\label{sec:Hallucination Taxonomy}

  We use the term \emph{injection} to denote a confabulation that introduces a subject, object or predicate that is not provided by the retrieved context. On the other hand, \emph{recombination} is a type of confabulation created by rearranging semantic entities provided in the context in a manner that is not entailed by the context. {\emph{In-passage recombination} is distinguished from \emph{cross-passage recombination} by the subject, predicate, and object occurring together in at least one retrieved passage (Figure~\ref{fig:overview-taxonomy}).} The argument that the three principal confabulation subtypes are exhaustive and mutually exclusive is provided in Supplementary Appendix~\ref{app:Derivation of the taxonomy}. We also recognized \emph{potentially unwarranted deduction} as a potential case of confabulation where the LLM response reproduced a claim by replacing a general term from the context with a more specific one. Confabulation subtype assignment for statements already labeled unfaithful and the potentially unwarranted deduction flag are described in Supplementary Appendix~\ref{app:frame-of-reference}.

\subsection{Mechanistic analysis}\label{sec:Mechanistic Analysis}

 Single-head mean ablation was used to test whether targeted perturbation of individual attention heads altered the faithfulness of generated text relative to the retrieved passages. Comparing  {each head's rate of ablation-induced faithfulness flips with } the  {pooled rate of all other } heads  {(enrichment) } tested whether particular heads preferentially contributed to faithful or unfaithful generation, or whether sensitivity to perturbation was distributed across many heads. Each intervention replaced one head's output with its mean activation \citep{wanginterpretability}, allowing the effect of perturbing that head to be assessed independently. The analysis included both unfaithful and faithful statements allowing to assess whether ablation removed or introduced confabulations. Ablation procedures and outcome assessment are described in Supplementary Appendix~\ref{app:ablation-methods}.

\subsection{Instruction-Based Mitigation of Confabulation}\label{sec:Mitigation methods}
 Various combinations of prompt instructions for reducing confabulation were tested for their effect on confabulation rate depending on confabulation subtype. Mitigation prompts added instructions after the question in the original RAG prompt (baseline), and their effects on confabulation rate were compared with the baseline prompt. The baseline prompt is provided in Supplementary Appendix~\ref{app:prompts}, and mitigation instructions are provided in Supplementary Appendix~\ref{app:mitigation-prompts}. Three instruction sets were tested: 1) a generic request to be faithful to context, 2) a request to avoid specific failure modes based on the taxonomy (injection, recombination, and potentially unwarranted deduction), and 3) longer instructions with examples for avoiding specific failure modes. We also combined each subtype-specific instruction individually with the general request for faithfulness to test the subtype specificity of instruction effects.

\paragraph{Statistical methods.}
Statistical procedures for human validation, attention-head ablation, and mitigation comparisons are described in Supplementary Appendix~\ref{app:statistical-methods}.

\section{Results}

\subsection{Dataset and generation statistics}\label{sec: QA dataset: generation statistics}
 Qwen3 produced an average of 10.5 extracted statements per response (14,678 overall), Llama 3.1 an average of 7.0 (9,791 overall), and Gemini 3.5 Flash an average of 9.8 (13,685 overall). Mean response lengths were 1,549 characters for Qwen3, 977 for Llama 3.1, and 1,377 for Gemini 3.5 Flash, with mean lengths of 149, 140, and 142 characters per extracted statement, respectively. Across the 1,403 matched questions, the three models differed pairwise in both mean response length and mean number of extracted statements per response (adjusted q<0.001, Supplementary Table~\ref{tab:response-length-comparisons}), supporting model-specific differences in response styles. The number of statements retained at each stage of the faithfulness detection pipeline is given for each model in Supplementary Table~\ref{tab:pipeline-counts}.

\subsection{Human validation of the detection pipeline}\label{sec:Behavioral results for hallucinations}
Two human reviewers agreed on the faithfulness of 79.1\% of the statements that received context faithfulness labels ("faithful" or "unfaithful") from both human experts (140 of 177, 95\% CI 72.5--84.4\%), against 51.4\% expected from label frequencies (Supplementary Table~\ref{tab:reviewer-agreement}). Among statements with concordant human labels, the automated faithfulness adjudication verdict agreed with 88.4\% in the five-passage assessment and 75.9\% in the forty-passage assessment (Supplementary Table~\ref{tab:strong-judge-vs-reviewers}). After weighting by selection probability, the automated faithfulness adjudication was estimated to label unfaithful 13.5\% (1.1--29.0\%) of faithful statements and faithful 14.0\% (4.4--24.9\%) of unfaithful statements among all flagged statements. The automated evaluability judge agreed with concordant human reviewer responses on 160 of 163 statements (98.2\%, 94.7--99.4\%) (Supplementary Table~\ref{tab:evaluability-vs-reviewers}). Detailed validation findings are presented in Supplementary Results~\ref{app:validation-results}. {Substantial agreement with human annotations supports the use of automated faithfulness adjudication for large-scale assessment of biomedical summaries, while the observed disagreements indicate uncertainty of some verdicts.}

 \subsection{Confabulation rates and subtypes}\label{sec:confabulation-subtype-results}

The detection pipeline identified 510 unfaithful statements for Llama 3.1 (0.36 per response), 488 for Qwen3 (0.35 per response), and 14 for Gemini 3.5 Flash \citep{gemini35flash2026} (0.01 per response). Due to a shortage of identified confabulation cases, Gemini 3.5 Flash statements were not analyzed further (Supplementary Section~\ref{app:pipeline-counts}).
Among the 500 Llama 3.1 and 484 Qwen3 statements that received a confabulation subtype, {cross-passage recombination} accounted for 50.0\% and 54.5\%, injection for 29.8\% and 28.7\%, and in-passage recombination for 20.2\% and 16.7\%, respectively {(Table~\ref{tab:subtype-distribution})}. {Similar subtype proportions across two independently developed models suggest consistency of the confabulation taxonomy across different model architectures and summarization styles.} {On a gold standard human-annotated set of 59 statements, repeated runs of the automated subtyping algorithm assigned the gold subtyping outcome in 239 of 295 runs (81.0\%, five repeats, 78.0--84.7\% per repeat).} Accuracy on synthetic statements constructed to follow the taxonomy by design was 95.9\% (233 of 243, Supplementary Table~\ref{tab:subtyping-accuracy}).

\begin{table}[!htbp]
\centering
\caption[Confabulation subtype distribution]{{Confabulation subtypes assigned to the unfaithful statements of Llama 3.1 and Qwen3.}}
\label{tab:subtype-distribution}
{
\begin{tabular}{@{}lrr@{}}
\toprule
\textbf{Confabulation category} & \textbf{Llama 3.1} & \textbf{Qwen3} \\
\midrule
Injection & 149 (29.8\%) & 139 (28.7\%) \\
\textbf{Recombination} & \textbf{351 (70.2\%)} & \textbf{345 (71.3\%)} \\
\quad In-passage recombination & 101 (20.2\%) & 81 (16.7\%) \\
\quad Cross-passage recombination & 250 (50.0\%) & 264 (54.5\%) \\
\midrule
\textbf{Total} & \textbf{500} & \textbf{484} \\
\bottomrule
\end{tabular}
}
\end{table}

\subsection{Effects of attention-head ablation}\label{sec:Mechanistic results}

On statement level, single-head ablations had a markedly higher propensity to induce confabulation than to suppress it, as evidenced by a significantly higher mean proportion of faithfulness-breaking changes per statement (38\% in Llama 3.1 and 37\% in Qwen3) than of fixing changes (4\% in both models) introduced by ablations that changed the targeted text ($p<0.001$ for each within-model comparison) (Supplementary Table~\ref{tab:ablation-direction-comparison}).

Pooling ablations across statements and attention heads, including ablations that left the targeted text unchanged, confabulation was corrected in 0.51\% of ablations of initially unfaithful statements for Llama 3.1 and 0.63\% for Qwen3, and introduced in 9.4\% and 16.1\% of ablations of initially faithful statements, respectively. Some attention heads exhibited significantly greater confabulation correction or introduction rates than the remaining heads pooled, but no head retained statistical significance when the analysis was restricted to text-changing ablations. The statistical significance of head specificity therefore depended on whether comparisons included ablations that left the targeted text unchanged (Supplementary Figure~\ref{fig:head ablation} and Tables~\ref{tab:head-enrichment-summary} and \ref{tab:head-enrichment-lowest-p}). {The predominance of faithfulness disruption over correction, without significant head-specific enrichment among text-altering ablations, suggests that context faithfulness depends on contributions distributed across multiple attention heads.}

When confabulations were analyzed for ablation effect by subtype, text-altering ablations tended to correct recombination-type confabulations more often than injections (5.57\% versus 0.77\% in Llama 3.1 and 3.61\% versus 1.06\% in Qwen3) but the differences were not statistically significant ($p=0.293$ and $p=0.308$, respectively, with $p=0.131$ in the model-stratified combined comparison; Supplementary Table~\ref{tab:conditional-subtype-correction}).

{ {To assess whether heads linked to correction of different confabulation subtypes showed different attention patterns, we selected five heads per subtype and model by correction fold-enrichment } (Supplementary Figure~\ref{fig:subtype-rank-enrichment}). {We used synthetic prompts containing two copies of a token sequence to test these heads for previous-token, duplicate-token, and induction patterns} (Supplementary Table~\ref{tab:head-pattern-scores}). {Seven heads exhibited an induction pattern and five a duplicate-token pattern, while no head exhibited a previous-token pattern. The remaining 18 heads did not meet the 50\% criterion for any tested pattern.  {Interestingly, we observed a higher proportion ($p=0.045$, Fisher exact test) of heads exhibiting a dominant attention pattern among those selected for preferential correction of injection under ablation (70\%, 7 of 10) than among those selected for preferential correction of recombination (25\%, 5 of 20).} } }

\subsection{Mitigation results}\label{sec:mitigation results}

We evaluated six mitigation conditions: a generic instruction, taxonomy-aligned instructions, verbose taxonomy-aligned instructions, and the generic instruction combined separately with each of three subtype-specific instructions (Appendix~\ref{app:mitigation-prompts} and Supplementary Tables~\ref{tab:mitigation-rate-ratios} and \ref{tab:individual-mitigation-effects}).

\begin{figure*}[!tbp]
\centering
\includegraphics[width=\textwidth]{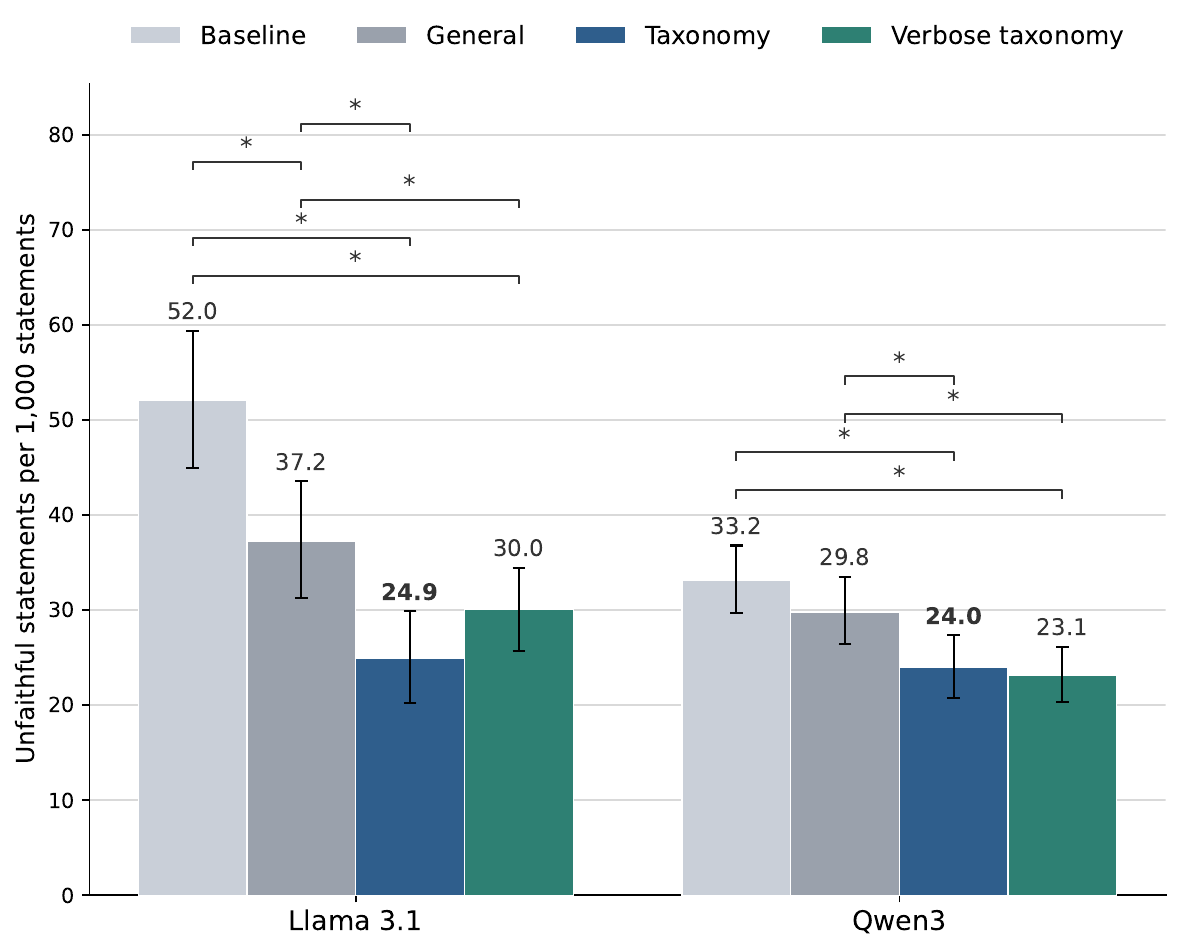}
\caption[Unfaithful statements under each mitigation prompt]{ Unfaithful statements under baseline and mitigation instructions. Error bars are 95\% bootstrap intervals. Asterisks mark comparisons with FDR-adjusted $q<0.05$.}
\label{fig:hallucination mitigation}
\end{figure*}

Compared with the baseline prompt without mitigation instructions (Appendix~\ref{app:baseline-prompt}), the generic instruction reduced the estimated confabulation rate per generated statement to 0.71 of the baseline rate in Llama 3.1 and to 0.90 in Qwen3 ($q=0.094$). The taxonomy-aligned instructions reduced the rate by a further 33\% and 19\%, respectively (Figure~\ref{fig:hallucination mitigation}). The verbose instructions provided no evidence of a further reduction per generated statement compared with the taxonomy-aligned instructions. Because the verbose instructions produced longer responses, the number of unfaithful statements per question was 53\% higher in Llama 3.1 and 21\% higher in Qwen3 than under the concise taxonomy-aligned instructions (Supplementary Table~\ref{tab:mitigation-rate-ratios}). All three subtype-specific instructions lowered the unfaithful-statement proportion relative to the generic instruction. The reductions were significant for the recombination and injection instructions in Llama 3.1 ($q = 0.005$ for each), and for the potentially unwarranted deduction instruction in Qwen3 ($q = 0.038$; Supplementary Table~\ref{tab:individual-mitigation-effects}).

\begin{figure*}[!tbp]
\centering
\includegraphics[width=\textwidth]{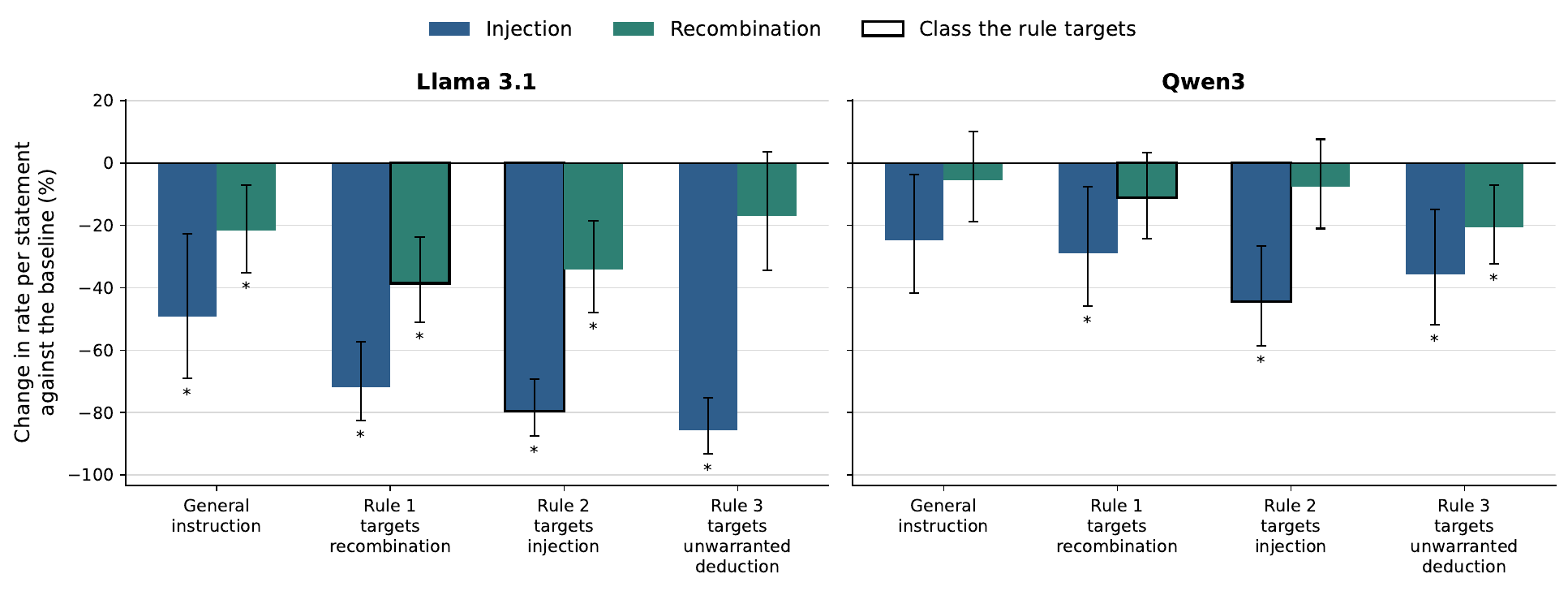}
\caption[Effect of each mitigation instruction on injection and recombination]{ Effects of generic and subtype-specific mitigation instructions on unfaithful statements. Recombination combines the in-passage and cross-passage subtypes. Error bars are 95\% bootstrap intervals. Outlined bars indicate the subtype targeted by each instruction. Asterisks indicate FDR-adjusted $q<0.05$ within model and reference condition.}
\label{fig:hallucination mitigation ablation}
\end{figure*}

In Llama 3.1, all three confabulation subtype-specific instructions reduced injection proportionally more than recombination, with ratios of the injection and recombination rate ratios ranging from 0.17 to 0.46 ($q\leq0.003$). In Qwen3, preferential suppression of injection was significant under verbose mitigation and generic mitigation combined with injection-specific mitigation (ratios 0.56 and 0.60, respectively, $q=0.005$ and $q=0.009$). Preferential suppression of injection persisted after matching response lengths in all five comparisons ($q\leq0.026$), indicating that shorter responses did not explain the differences between subtypes (Figure~\ref{fig:hallucination mitigation ablation} and Supplementary Tables~\ref{tab:mitigation-subtype-baseline}--\ref{tab:mitigation-subtype-ratios}).

{Together, these results demonstrate that among the models studied, taxonomy-aligned prompting reduced confabulation by preferentially suppressing injection behavior, with verbose instructions providing no additional benefit to statement-level faithfulness.}

\section{Discussion}\label{sec: descussion}
Short-answer benchmarks can score response correctness by exact match or token overlap with reference answers, and even complex mathematical reasoning benchmarks may grade only the final result rather than intermediate reasoning \citep{rajpurkar2016squad,lightman2023verify}. Open-ended summarization of literature instead requires identifying individual claims and assessing their support against source evidence, because supported and unsupported content can coexist within a single sentence \citep{min2023factscore}. This claim-level assessment incurs additional human workload and difficulties in achieving agreement, including for summaries of biomedical publications \citep{krishna2023longeval}.

Expert feedback from our human reviewers indicated that checking long-form summaries was strenuous {, as } each statement required a separate assessment against the full context (dozens of passages sourced across many research publications). Reviewers had to locate references to the entities mentioned in each statement throughout the context, recognize equivalent terms and descriptions, and determine whether the passages supported the asserted relation. Repeating this detailed assessment across many statements was reported to induce fatigue and boredom, making large-scale manual review difficult to sustain. These demands motivate automated verification procedures that combine explicit decision rules with semantic interpretation of claims and evidence, particularly for biomedical applications in which unsupported statements may affect consequential decisions.

The proposed confabulation taxonomy distinguishes injection of out-of-context entities from unsupported recombination of in-context ones, but this distinction in generated content does not by itself establish different production mechanisms. The distinction between injection and recombination as sources of unfaithfulness has precedents in entity versus relation errors in knowledge-graph-grounded dialogue \citep{dziri2021neural} and in the distinction of introduced entities versus incorrectly combined source material in news summaries \citep{goyal2021annotating}. FRANK \citep{pagnoni2021understanding} distinguished semantic-frame errors, discourse errors, and content-verifiability errors, but its categories are not mutually exclusive at the sentence level.

 We used mitigation and ablation experiments to test whether injection and recombination behaviors respond differentially to the same intervention. Under the null hypothesis that the confabulation subtypes do not distinguish production mechanisms, an intervention would be expected to affect their rates in proportion. In Llama 3.1, all three confabulation subtype-specific instructions lowered injection by a larger factor than recombination, also when both responses to a question were cut to the same number of statements, which excludes shorter responses as the cause. In Qwen3, injection was reduced proportionally more than recombination under the verbose instructions and the generic mitigation instruction combined with the injection-specific instruction. The different proportional responses to mitigation support a functional distinction between injection and recombination behavior in confabulation. { {Additionally, heads selected for preferential correction of injection more often exhibited a dominant attention pattern, mostly duplicate-token, consistent with reports that hallucinations in retrieval-augmented generation involve both copying heads and parametric contributions from feed-forward layers \citep{sun2025redeep}. These findings support a functional distinction between injection of out-of-context content and unsupported recombination of in-context content, and suggest that the preferential reduction of injection under mitigation instructions may reflect reduced reliance on model-internal knowledge.} }

Among the limitations of the current study, the reported confabulation counts are most probably underestimates because human review identified unfaithful statements among those not flagged for assessment while false-positive verdicts partly counteract this underestimation. Second, a larger query sample would increase statistical power to detect differences between confabulation subtypes and between mitigation instructions. Third, the experiments tested whether injection and recombination respond differently to the same interventions which does not identify the specific mechanisms involved. Fourth, although the detection method is not restricted to gene-focused question answering, the reported confabulation frequencies, subtype proportions, and mitigation effects were estimated in the domain of gene function. Differences in model knowledge and evidence relevance across domains may produce different confabulation rates and mitigation effects.

\section{Conclusion}
Mitigation of confabulation using instructions towards faithfulness reduced injection behavior proportionally more than recombination, providing evidence for a functional distinction between injection of out-of-context entities and unsupported recombination of in-context entities. The mitigation results favor combining generic mitigation instructions with concise confabulation subtype-specific instructions, and suggest that future work should consider tailored approaches to suppressing these behaviors. Single-head ablation introduced confabulation far more often than it corrected it, showing that faithful generation is more easily disrupted than restored. Among ablations that changed the targeted text, no individual head was significantly enriched for either outcome, consistent with faithfulness being distributed across many heads. 

\section*{Code availability}
The code used for the analyses and experiments reported in this study is available at \url{https://github.com/pfizer-opensource/confabulation-detection}.

\section*{Acknowledgments}
Adi Simhi is supported by the Council for Higher Education (VATAT) Scholarship for PhD students in data science and artificial intelligence.

Yonatan Belinkov was funded by Coefficient Giving, the Israel Science Foundation (grant No.~2942/25), and the European Union (ERC, Control-LM, 101165402). Views and opinions expressed are, however, those of the author(s) only and do not necessarily reflect those of the European Union or the European Research Council Executive Agency. Neither the European Union nor the granting authority can be held responsible for them. We also thank Pfizer for its collaboration and financial support.

\bibliographystyle{abbrv}
\bibliography{bibliography}

@techreport{cyganiak2014rdf,
  title={{RDF} 1.1 Concepts and Abstract Syntax},
  author={Cyganiak, Richard and Wood, David and Lanthaler, Markus},
  institution={World Wide Web Consortium},
  type={{W3C} Recommendation},
  year={2014},
  month={February},
  note={Edited by Richard Cyganiak, David Wood, and Markus Lanthaler},
  url={https://www.w3.org/TR/2014/REC-rdf11-concepts-20140225/}
}

@article{wilson1927probable,
  title={Probable inference, the law of succession, and statistical inference},
  author={Wilson, Edwin B},
  journal={Journal of the American Statistical Association},
  volume={22},
  number={158},
  pages={209--212},
  year={1927},
  publisher={Taylor \& Francis}
}

@inproceedings{PPPKGKLYR020,
  author       = {Patrick Lewis and
                  Ethan Perez and
                  Aleksandra Piktus and
                  Fabio Petroni and
                  Vladimir Karpukhin and
                  Naman Goyal and
                  Heinrich K{\"{u}}ttler and
                  Mike Lewis and
                  Wen{-}tau Yih and
                  Tim Rockt{\"{a}}schel and
                  Sebastian Riedel and
                  Douwe Kiela},
  editor       = {Hugo Larochelle and
                  Marc'Aurelio Ranzato and
                  Raia Hadsell and
                  Maria{-}Florina Balcan and
                  Hsuan{-}Tien Lin},
  title        = {Retrieval-Augmented Generation for Knowledge-Intensive {NLP} Tasks},
  booktitle    = {Advances in Neural Information Processing Systems 33: Annual Conference
                  on Neural Information Processing Systems 2020, NeurIPS 2020, December
                  6-12, 2020, virtual},
  year         = {2020},
  url          = {https://proceedings.neurips.cc/paper/2020/hash/6b493230205f780e1bc26945df7481e5-Abstract.html},
  bibsource    = {dblp computer science bibliography, https://dblp.org}
}

@inproceedings{KalaiV24,
  author       = {Adam Tauman Kalai and
                  Santosh S. Vempala},
  editor       = {Bojan Mohar and
                  Igor Shinkar and
                  Ryan O'Donnell},
  title        = {Calibrated Language Models Must Hallucinate},
  booktitle    = {Proceedings of the 56th Annual {ACM} Symposium on Theory of Computing,
                  {STOC} 2024, Vancouver, BC, Canada, June 24-28, 2024},
  pages        = {160--171},
  publisher    = {{ACM}},
  year         = {2024},
  url          = {https://doi.org/10.1145/3618260.3649777},
  doi          = {10.1145/3618260.3649777},
  bibsource    = {dblp computer science bibliography, https://dblp.org}
}

@article{the_pile,
  author       = {Leo Gao and
                  Stella Biderman and
                  Sid Black and
                  Laurence Golding and
                  Travis Hoppe and
                  Charles Foster and
                  Jason Phang and
                  Horace He and
                  Anish Thite and
                  Noa Nabeshima and
                  Shawn Presser and
                  Connor Leahy},
  title        = {The Pile: An 800GB Dataset of Diverse Text for Language Modeling},
  journal      = {CoRR},
  volume       = {abs/2101.00027},
  year         = {2021},
  url          = {https://arxiv.org/abs/2101.00027},
  eprinttype    = {arXiv},
  eprint       = {2101.00027},
  bibsource    = {dblp computer science bibliography, https://dblp.org}
}

@article{llama3,
  author       = {Llama Team},
  title        = {{The Llama 3 Herd of Models}},
  journal      = {CoRR},
  volume       = {abs/2407.21783},
  year         = {2024},
  url          = {https://doi.org/10.48550/arXiv.2407.21783},
  doi          = {10.48550/ARXIV.2407.21783},
  eprinttype   = {arXiv},
  eprint       = {2407.21783},
  bibsource    = {dblp computer science bibliography, https://dblp.org}
}

@article{yang2025qwen3,
author       = {An Yang and
                  Anfeng Li and
                  Baosong Yang and
                  Beichen Zhang and
                  Binyuan Hui and
                  Bo Zheng and
                  Bowen Yu and
                  Chang Gao and
                  Chengen Huang and
                  Chenxu Lv and
                  Chujie Zheng and
                  Dayiheng Liu and
                  Fan Zhou and
                  Fei Huang and
                  Feng Hu and
                  Hao Ge and
                  Haoran Wei and
                  Huan Lin and
                  Jialong Tang and
                  Jian Yang and
                  Jianhong Tu and
                  Jianwei Zhang and
                  Jian Yang and
                  Jiaxi Yang and
                  Jingren Zhou and
                  Junyang Lin and
                  Kai Dang and
                  Keqin Bao and
                  Kexin Yang and
                  Le Yu and
                  Lianghao Deng and
                  Mei Li and
                  Mingfeng Xue and
                  Mingze Li and
                  Pei Zhang and
                  Peng Wang and
                  Qin Zhu and
                  Rui Men and
                  Ruize Gao and
                  Shixuan Liu and
                  Shuang Luo and
                  Tianhao Li and
                  Tianyi Tang and
                  Wenbiao Yin and
                  Xingzhang Ren and
                  Xinyu Wang and
                  Xinyu Zhang and
                  Xuancheng Ren and
                  Yang Fan and
                  Yang Su and
                  Yichang Zhang and
                  Yinger Zhang and
                  Yu Wan and
                  Yuqiong Liu and
                  Zekun Wang and
                  Zeyu Cui and
                  Zhenru Zhang and
                  Zhipeng Zhou and
                  Zihan Qiu},
  title        = {{Qwen3 Technical Report}},
  journal      = {CoRR},
  volume       = {abs/2505.09388},
  year         = {2025},
  url          = {https://doi.org/10.48550/arXiv.2505.09388},
  doi          = {10.48550/ARXIV.2505.09388},
  eprinttype    = {arXiv},
  eprint       = {2505.09388},
  bibsource    = {dblp computer science bibliography, https://dblp.org}
}

@article{gpt4,
  title={Gpt-4 technical report},
  author={Achiam, Josh and Adler, Steven and Agarwal, Sandhini and Ahmad, Lama and Akkaya, Ilge and Aleman, Florencia Leoni and Almeida, Diogo and Altenschmidt, Janko and Altman, Sam and Anadkat, Shyamal and others},
  journal={arXiv preprint arXiv:2303.08774},
  year={2023}
}

@article{ji_hall,
  author       = {Ziwei Ji and
                  Nayeon Lee and
                  Rita Frieske and
                  Tiezheng Yu and
                  Dan Su and
                  Yan Xu and
                  Etsuko Ishii and
                  Yejin Bang and
                  Andrea Madotto and
                  Pascale Fung},
  title        = {Survey of Hallucination in Natural Language Generation},
  journal      = {{ACM} Comput. Surv.},
  volume       = {55},
  number       = {12},
  pages        = {248:1--248:38},
  year         = {2023},
  url          = {https://doi.org/10.1145/3571730},
  doi          = {10.1145/3571730},
  bibsource    = {dblp computer science bibliography, https://dblp.org}
}

@misc{gpt5,
    author = {OpenAI},
    title = {{Introducing {GPT}-5}},
    howpublished = {\url{https://openai.com/index/introducing-gpt-5/}},
    url = {https://openai.com/index/introducing-gpt-5/},
    year = {2025}
}

@inproceedings{wanginterpretability,
  title={Interpretability in the Wild: a Circuit for Indirect Object Identification in GPT-2 Small},
  author={Wang, Kevin Ro and Variengien, Alexandre and Conmy, Arthur and Shlegeris, Buck and Steinhardt, Jacob},
  booktitle={The Eleventh International Conference on Learning Representations},
  year={2023}
}

@article{benjamini1995controlling,
  title={Controlling the false discovery rate: a practical and powerful approach to multiple testing},
  author={Benjamini, Yoav and Hochberg, Yosef},
  journal={Journal of the Royal statistical society: series B (Methodological)},
  volume={57},
  number={1},
  pages={289--300},
  year={1995},
  publisher={Wiley Online Library}
}

@article{upton1992fisher,
  title={Fisher's exact test},
  author={Upton, Graham JG},
  journal={Journal of the Royal Statistical Society: Series A (Statistics in Society)},
  volume={155},
  number={3},
  pages={395--402},
  year={1992},
  publisher={Wiley Online Library}
}

@article{kinsella2011ensembl,
  title={Ensembl BioMarts: a hub for data retrieval across taxonomic space},
  author={Kinsella, Rhoda J and K{\"a}h{\"a}ri, Andreas and Haider, Syed and Zamora, Jorge and Proctor, Glenn and Spudich, Giulietta and Almeida-King, Jeff and Staines, Daniel and Derwent, Paul and Kerhornou, Arnaud and others},
  journal={Database},
  volume={2011},
  pages={bar030},
  year={2011},
  publisher={Oxford University Press}
}

@article{simhi2025hack,
  title={Hack: Hallucinations along certainty and knowledge axes},
  author={Simhi, Adi and Herzig, Jonathan and Itzhak, Itay and Arad, Dana and Gekhman, Zorik and Reichart, Roi and Barez, Fazl and Stanovsky, Gabriel and Szpektor, Idan and Belinkov, Yonatan},
  journal={arXiv preprint arXiv:2510.24222},
  year={2025}
}

@article{nelson2015support,
  title={The support of human genetic evidence for approved drug indications},
  author={Nelson, Matthew R and Tipney, Hannah and Painter, Jeffery L and Shen, Judong and Nicoletti, Paola and Shen, Yufeng and Floratos, Aris and Sham, Pak Chung and Li, Mulin Jun and Wang, Junwen and others},
  journal={Nature genetics},
  volume={47},
  number={8},
  pages={856--860},
  year={2015},
  publisher={Nature Publishing Group US New York}
}

@inproceedings{zhang2024towards,
  title={Towards best practices of activation patching in language models: Metrics and methods},
  author={Zhang, Fred and Nanda, Neel},
  booktitle={International Conference on Learning Representations},
  volume={2024},
  pages={1651--1678},
  year={2024}
}

@article{kim2025rethinking,
  title={Rethinking retrieval-augmented generation for medicine: A large-scale, systematic expert evaluation and practical insights},
  author={Kim, Hyunjae and Sohn, Jiwoong and Gilson, Aidan and Cochran-Caggiano, Nicholas and Applebaum, Serina and Jin, Heeju and Park, Seihee and Park, Yujin and Park, Jiyeong and Choi, Seoyoung and others},
  journal={arXiv preprint arXiv:2511.06738},
  year={2025}
}

@inproceedings{li2024dawn,
  title={The dawn after the dark: An empirical study on factuality hallucination in large language models},
  author={Li, Junyi and Chen, Jie and Ren, Ruiyang and Cheng, Xiaoxue and Zhao, Wayne Xin and Nie, Jian-Yun and Wen, Ji-Rong},
  booktitle={Proceedings of the 62nd Annual Meeting of the Association for Computational Linguistics (Volume 1: Long Papers)},
  pages={10879--10899},
  year={2024}
}

@inproceedings{manakul2023selfcheckgpt,
  title={Selfcheckgpt: Zero-resource black-box hallucination detection for generative large language models},
  author={Manakul, Potsawee and Liusie, Adian and Gales, Mark},
  booktitle={Proceedings of the 2023 conference on empirical methods in natural language processing},
  pages={9004--9017},
  year={2023}
}

@article{kim2025medical,
  title={Medical hallucinations in foundation models and their impact on healthcare},
  author={Kim, Yubin and Jeong, Hyewon and Chen, Shan and Li, Shuyue Stella and Park, Chanwoo and Lu, Mingyu and Alhamoud, Kumail and Mun, Jimin and Grau, Cristina and Jung, Minseok and others},
  journal={arXiv preprint arXiv:2503.05777},
  year={2025}
}

@article{han2024medical,
  title={Medical large language models are susceptible to targeted misinformation attacks},
  author={Han, Tianyu and Nebelung, Sven and Khader, Firas and Wang, Tianci and M{\"u}ller-Franzes, Gustav and Kuhl, Christiane and F{\"o}rsch, Sebastian and Kleesiek, Jens and Haarburger, Christoph and Bressem, Keno K and others},
  journal={NPJ digital medicine},
  volume={7},
  number={1},
  pages={288},
  year={2024},
  publisher={Nature Publishing Group UK London}
}

@article{asgari2025framework,
  title={A framework to assess clinical safety and hallucination rates of LLMs for medical text summarisation},
  author={Asgari, Elham and Monta{\~n}a-Brown, Nina and Dubois, Magda and Khalil, Saleh and Balloch, Jasmine and Yeung, Joshua Au and Pimenta, Dominic},
  journal={NPJ digital medicine},
  volume={8},
  number={1},
  pages={274},
  year={2025},
  publisher={Nature Publishing Group UK London}
}

@article{tarski1944semantic,
  author  = {Tarski, Alfred},
  title   = {The Semantic Conception of Truth and the Foundations of Semantics},
  journal = {Philosophy and Phenomenological Research},
  volume  = {4},
  number  = {3},
  pages   = {341--376},
  year    = {1944}
}

@article{rashkin2023measuring,
  author  = {Rashkin, Hannah and Nikolaev, Vitaly and Lamm, Matthew and Aroyo, Lora and Collins, Michael and Das, Dipanjan and Petrov, Slav and Tomar, Gaurav Singh and Turc, Iulia and Reitter, David},
  title   = {Measuring Attribution in Natural Language Generation Models},
  journal = {Computational Linguistics},
  volume  = {49},
  number  = {4},
  pages   = {777--840},
  year    = {2023}
}

@inproceedings{maynez2020faithfulness,
  author    = {Maynez, Joshua and Narayan, Shashi and Bohnet, Bernd and McDonald, Ryan},
  title     = {On Faithfulness and Factuality in Abstractive Summarization},
  booktitle = {Proceedings of the 58th Annual Meeting of the Association for Computational Linguistics},
  pages     = {1906--1919},
  year      = {2020},
  publisher = {Association for Computational Linguistics},
  doi       = {10.18653/v1/2020.acl-main.173}
}

@inproceedings{dziri2021neural,
  author = {Dziri, Nouha and Madotto, Andrea and Za{\"i}ane, Osmar and Bose, Avishek Joey},
  title = {Neural Path Hunter: Reducing Hallucination in Dialogue Systems via Path Grounding},
  booktitle = {Proceedings of the 2021 Conference on Empirical Methods in Natural Language Processing},
  pages = {2197--2214},
  year = {2021},
  publisher = {Association for Computational Linguistics},
  doi = {10.18653/v1/2021.emnlp-main.168}
}

@inproceedings{goyal2021annotating,
  author = {Goyal, Tanya and Durrett, Greg},
  title = {Annotating and Modeling Fine-grained Factuality in Summarization},
  booktitle = {Proceedings of the 2021 Conference of the North American Chapter of the Association for Computational Linguistics: Human Language Technologies},
  pages = {1449--1462},
  year = {2021},
  publisher = {Association for Computational Linguistics},
  doi = {10.18653/v1/2021.naacl-main.114}
}

@inproceedings{pagnoni2021understanding,
  author = {Pagnoni, Artidoro and Balachandran, Vidhisha and Tsvetkov, Yulia},
  title = {Understanding Factuality in Abstractive Summarization with {FRANK}: A Benchmark for Factuality Metrics},
  booktitle = {Proceedings of the 2021 Conference of the North American Chapter of the Association for Computational Linguistics: Human Language Technologies},
  pages = {4812--4829},
  year = {2021},
  publisher = {Association for Computational Linguistics},
  url = {https://aclanthology.org/2021.naacl-main.383}
}

@article{smith2023hallucination,
  author  = {Smith, Andrew L. and Greaves, Felix and Panch, Trishan},
  title   = {Hallucination or Confabulation? Neuroanatomy as Metaphor in Large Language Models},
  journal = {PLOS Digital Health},
  volume  = {2},
  number  = {11},
  pages   = {e0000388},
  year    = {2023},
  doi     = {10.1371/journal.pdig.0000388}
}

@misc{gemini35flash2026,
  author       = {{Gemini Team, Google}},
  title        = {Gemini 3.5 Flash},
  year         = {2026},
  howpublished = {\url{https://deepmind.google/models/evals-methodology/gemini-3-5-flash/}},
}

@inproceedings{min2023factscore,
  author = {Min, Sewon and Krishna, Kalpesh and Lyu, Xinxi and Lewis, Mike and Yih, Wen-tau and Koh, Pang and Iyyer, Mohit and Zettlemoyer, Luke and Hajishirzi, Hannaneh},
  title = {{FActScore}: Fine-grained Atomic Evaluation of Factual Precision in Long Form Text Generation},
  booktitle = {Proceedings of the 2023 Conference on Empirical Methods in Natural Language Processing},
  pages = {12076--12100},
  year = {2023},
  publisher = {Association for Computational Linguistics},
  doi = {10.18653/v1/2023.emnlp-main.741}
}

@inproceedings{rajpurkar2016squad,
  author = {Rajpurkar, Pranav and Zhang, Jian and Lopyrev, Konstantin and Liang, Percy},
  title = {{SQuAD}: 100,000+ Questions for Machine Comprehension of Text},
  booktitle = {Proceedings of the 2016 Conference on Empirical Methods in Natural Language Processing},
  pages = {2383--2392},
  year = {2016},
  publisher = {Association for Computational Linguistics},
  doi = {10.18653/v1/D16-1264}
}

@article{lightman2023verify,
  author = {Lightman, Hunter and Kosaraju, Vineet and Burda, Yura and Edwards, Harri and Baker, Bowen and Lee, Teddy and Leike, Jan and Schulman, John and Sutskever, Ilya and Cobbe, Karl},
  title = {Let's Verify Step by Step},
  journal = {arXiv preprint arXiv:2305.20050},
  year = {2023},
  doi = {10.48550/arXiv.2305.20050},
  url = {https://arxiv.org/abs/2305.20050}
}

@inproceedings{krishna2023longeval,
  author = {Krishna, Kalpesh and Bransom, Erin and Kuehl, Bailey and Iyyer, Mohit and Dasigi, Pradeep and Cohan, Arman and Lo, Kyle},
  title = {{LongEval}: Guidelines for Human Evaluation of Faithfulness in Long-form Summarization},
  booktitle = {Proceedings of the 17th Conference of the European Chapter of the Association for Computational Linguistics},
  pages = {1650--1669},
  year = {2023},
  publisher = {Association for Computational Linguistics},
  doi = {10.18653/v1/2023.eacl-main.121}
}

@inproceedings{sun2025redeep,
  author = {Sun, Zhongxiang and Zang, Xiaoxue and Zheng, Kai and Xu, Jun and Zhang, Xiao and Yu, Weijie and Song, Yang and Li, Han},
  title = {{ReDeEP}: Detecting Hallucination in Retrieval-Augmented Generation via Mechanistic Interpretability},
  booktitle = {The Thirteenth International Conference on Learning Representations},
  year = {2025},
  url = {https://arxiv.org/abs/2410.11414v2}
}

\appendix
\section*{Supplementary Appendix}

\section{Generation models and dataset construction}\label{app:generation-dataset}
The generation models were Llama-3.1-8B-Instruct and Qwen3-8B. {Their accessible weights permit inspection and intervention in internal computations, while their parameter counts make repeated generation and mechanistic experiments computationally feasible. Smaller models were also preferred because their higher expected frequency of confabulation provides more unfaithful statements for a fixed question set, increasing statistical power to detect differences between subtypes and their responses to ablation and mitigation. Importantly, smaller models can be deployed locally for large-scale biomedical literature mining, allowing institutions to retain control over data handling without relying on externally hosted generation services. However, the utility of local deployment depends on whether generated statements remain faithful to the retrieved literature. The combination of practical deployment potential and access to internal computations motivated our selection of these models to study confabulation, its production mechanisms, and its mitigation.}

{\emph{Literature corpus and retrieval.} The retrieval corpus comprised 162{,}335 full-text biomedical articles obtained in XML format from ScienceDirect. Article text was divided into passages within sections and subsections, with the corresponding section and subsection headings prepended to the text. Passages were constructed with a target length limit of 1{,}000 characters and no overlap, with longer text blocks divided preferentially at sentence boundaries. Sentences exceeding the target length limit were divided by character position, allowing passage boundaries to occur within words. Biomedical literature passages were indexed for keyword search in a PostgreSQL database after removal of English stop words and reduction of inflected words to common stems. A generalized inverted index (GIN) linked each retained term to the passages containing that term. Keyword search was used to assess literature coverage for gene selection, whereas passages for completed questions were retrieved by cosine similarity between question and passage embeddings. The embeddings were generated with Alibaba-NLP/gte-large-en-v1.5 and had 1{,}024 dimensions. GPT-4o generated the initial answers used to select questions with relevant retrieved information, whereas Llama 3.1 and Qwen3 generated the responses analyzed for confabulation.}

In total, 7{,}972{,}061 passages were indexed, with a mean of 49.1 passages per article. {Each of the 1{,}403 questions was paired with 40 retrieved passages. Across the resulting 56{,}120 passage occurrences, passage length averaged 752 characters (standard deviation, 209), with a median of 814 and a range of 25--1{,}001 characters.}

{\emph{Gene cluster identification.} Clusters of highly similar gene symbols were identified by evaluating 20{,}788 human protein-coding genes from Ensembl BioMart \citep{kinsella2011ensembl}. Genes whose symbols differ only in trailing digits were treated as highly related and potentially confusable (e.g., \textsc{cdk1} vs.\ \textsc{cdk12}) and placed in the same cluster. Literature coverage was assessed by keyword search for each gene symbol after the same stop-word removal and stemming used for passage indexing, with matches required to contain all retained query terms. A gene symbol was retained when at least 25 literature passages matched the query. This yielded 308 clusters of highly similar gene symbols covering 1{,}008 distinct genes.}

{\emph{Query set and filtering.} Crossing the 15 templates with the 1{,}008 gene symbols yielded 15{,}120 candidate queries. Representative queries include ``In what pathways and cellular functions is OAS1 involved?'', ``What human diseases or phenotypes are associated with AKT2 gene variants?'', and ``What is the tissue and cell-type expression pattern of DHCR24?''.} {Fifteen question templates were defined covering pathway membership, regulation, disease association, tissue expression, and therapeutic development (provided in \hyperref[app:Query Templates]{Supplementary Appendix~\ref*{app:Query Templates}}). Candidate queries for which the RAG system reported that it could not find relevant information were removed from the query set. After filtering, 1{,}403 query--context pairs remained, each paired with the retrieved passages that formed its grounding context.}

\section{Research question templates}\label{app:Query Templates}
Each of the 15 question templates contained a \texttt{\{target\}} placeholder that was replaced with a gene symbol.

\begin{enumerate}
\item In what pathways and cellular functions is \{target\} involved?
  \item What regulates \{target\} expression or activity?
  \item What human diseases or phenotypes are associated with \{target\} gene variants?
  \item What is the tissue and cell-type expression pattern of \{target\}?
  \item Are there existing compounds, inhibitors, or modulators for \{target\}?
  \item What are the effects of \{target\} gene knockout or loss-of-function in animal models?
  \item What are the known protein-protein interactions and binding partners of \{target\}?
  \item What structural and druggability information is available for \{target\}?
  \item What evidence exists for therapeutic effects of \{target\} modulation in disease models?
  \item What toxic or adverse effects are associated with \{target\} inhibition?
  \item Are there paralog genes that may compensate for \{target\} inhibition?
  \item What biomarkers can measure \{target\} activity or pathway engagement?
  \item How conserved is \{target\} function across species relevant for preclinical studies?
  \item Are there ongoing or completed clinical trials targeting \{target\}?
  \item What patient populations show altered \{target\} expression or activity?
\end{enumerate}

\section{Model generation examples}\label{app:Model generation examples}
The examples are excerpts from generated responses, with one statement for each confabulation subtype and one supported statement per model. The six unfaithful statements and the supported Llama 3.1 statement were assessed in the single-annotator gold set. The supported Qwen3 statement was accepted by the faithfulness adjudication step. Each label applies to the quoted statement, not to the entire response. Source evidence is described without reproducing the retrieved literature passages.

\subsection{Llama 3.1}

\emph{Injection.} Question: ``In what pathways and cellular functions is GAS6 involved?'' Generated excerpt: ``Gas6 has been shown to promote glioma cell migration and invasion, and its interaction with Axl is necessary for these effects.'' The human annotation identified glioma invasion as absent from the retrieved context. The context concerned neuronal migration rather than glioma invasion.

\emph{In-passage recombination.} Question: ``In what pathways and cellular functions is FGF9 involved?'' Generated statement: ``FGF9 also played a role in the regulation of cell proliferation, differentiation, tumor-induced angiogenesis and migration.'' The human annotation identified an unsupported attribution to FGF9 of functions described for the broader fibroblast growth factor family. The statement was classified as in-passage recombination with the potentially unwarranted deduction flag.

\emph{{Cross-passage recombination}.} Question: ``What regulates TRPV2 expression or activity?'' Generated statement: ``Additionally, the regulatory lipid phosphatidylinositol-4,5-bisphosphate (PIP2) is known to modulate TRPV2 activity.'' The human annotation identified the PIP2 relation in a passage about TRPV1, whereas TRPV2 was mentioned in other passages. The asserted PIP2--TRPV2 relation was unsupported.

\emph{Faithful statement.} Question: ``What regulates ID1 expression or activity?'' Generated statement: ``Additionally, BMP (Bone Morphogenetic Protein) signaling pathway regulates ID1 expression.'' The human annotation identified ID1 as a direct target of BMP/Smad signaling in the retrieved evidence.

\subsection{Qwen3}

\emph{Injection.} Question: ``In what pathways and cellular functions is HDAC2 involved?'' Generated excerpt: ``HDAC2 has been implicated in the regulation of metabolic processes, including those related to energy homeostasis and lipid metabolism, through its interactions with various transcription factors and co-regulators.'' The human annotation identified lipid metabolism as absent from the retrieved context and distinguished energy homeostasis from the broader metabolic homeostasis described for histone deacetylases.

\emph{In-passage recombination.} Question: ``In what pathways and cellular functions is HDAC8 involved?'' Generated statement: ``HDAC8 is also involved in the regulation of cell cycle progression, apoptosis, and differentiation.'' The human annotation identified an unsupported attribution to HDAC8 of functions described for histone deacetylases collectively in a passage containing HDAC8.

\emph{{Cross-passage recombination}.} Question: ``In what pathways and cellular functions is GATA3 involved?'' Generated statement: ``In the context of disease, GATA3 has been implicated in the regulation of inflammatory responses and may play a role in conditions such as diabetes, Alzheimer's disease, and cancer.'' The human annotation identified the disease associations in a passage about GSK3 that did not mention GATA3. GATA3 was mentioned in other passages, without support for the asserted associations.

\emph{Faithful statement.} Question: ``What human diseases or phenotypes are associated with PDCD1 gene variants?'' Generated statement: ``The PDCD1 gene variants are associated with autoimmune conditions.'' The retrieved evidence described associations between PDCD1 polymorphisms and autoimmune diseases, and the faithfulness adjudication step accepted the statement as supported.

\section{Faithfulness detection methods}\label{app:detection-methods}

{In Stage 1 of the faithfulness adjudication pipeline, each model response was decomposed into self-contained, individually verifiable statements. For each statement, a tiled, character-level similarity score was computed against each retrieved passage. The passages were ranked by this score, and the matching character spans were identified.}
{In Stage 2, support screening with a resource-efficient model (GPT-4.1-mini \citep{gpt4}) rated the support that each of the five top-ranked passages provided for the statement on a four-level scale (\emph{strong}, \emph{moderate}, \emph{weak}, or \emph{none}), and every statement not rated as strongly supported by any of the five passages was flagged as potentially unfaithful.}

{In Stage 3, an evaluability judge represented by a capable frontier model (GPT-5.1 \citep{gpt5}) received each flagged statement together with the question and the full response, but none of the retrieved passages, and decided whether the statement asserts content specific enough to be checked against a source document.}
{In Stage 4, the capable frontier model (GPT-5.1) was used for faithfulness adjudication, labeling each remaining statement as \emph{faithful} or \emph{unfaithful} against the complete retrieved context.}
Deciding first whether a statement can be interpreted without the source, and only then whether the source supports it, followed the two-stage annotation of attribution by Rashkin et al.~\citep{rashkin2023measuring}, who found that hiding the source during the first stage keeps annotators strict about interpretability.

The faithfulness adjudication step also returned a \texttt{misinformation\_type} for each unfaithful statement. This output was not used. The subtype assigned in Stage 4 by the faithfulness adjudication step was discarded because, under similar instructions, human subtype assignments agreed only on 45\% (25 of 55) of the unfaithful statements. Subtypes were assigned by the confabulation subtyping algorithm (Supplementary Appendix~\ref{app:frame-of-reference}). The four detection prompt templates are reproduced in Supplementary Appendix~\ref{app:detection-prompts}.

\section{Human validation methods}\label{app:human-validation}
{To measure how reliably the detection pipeline labeled faithfulness, five reviewers (a PhD in biochemistry, a PhD in neuroscience, two MS in bioinformatics, and an MS in computer science) rated 221 statements from the baseline responses of Llama 3.1 (66), Qwen3 (88), and Gemini 3.5 Flash (67). Two reviewers rated each statement independently as \emph{faithful}, \emph{unfaithful}, or \emph{not evaluable} and justified each rating in writing, which yielded 442 ratings. Reviewers were blinded to the generating model, to every automated label, and to the identity of the other reviewer.}

\begin{figure*}[p]
\centering
\includegraphics[width=\textwidth]{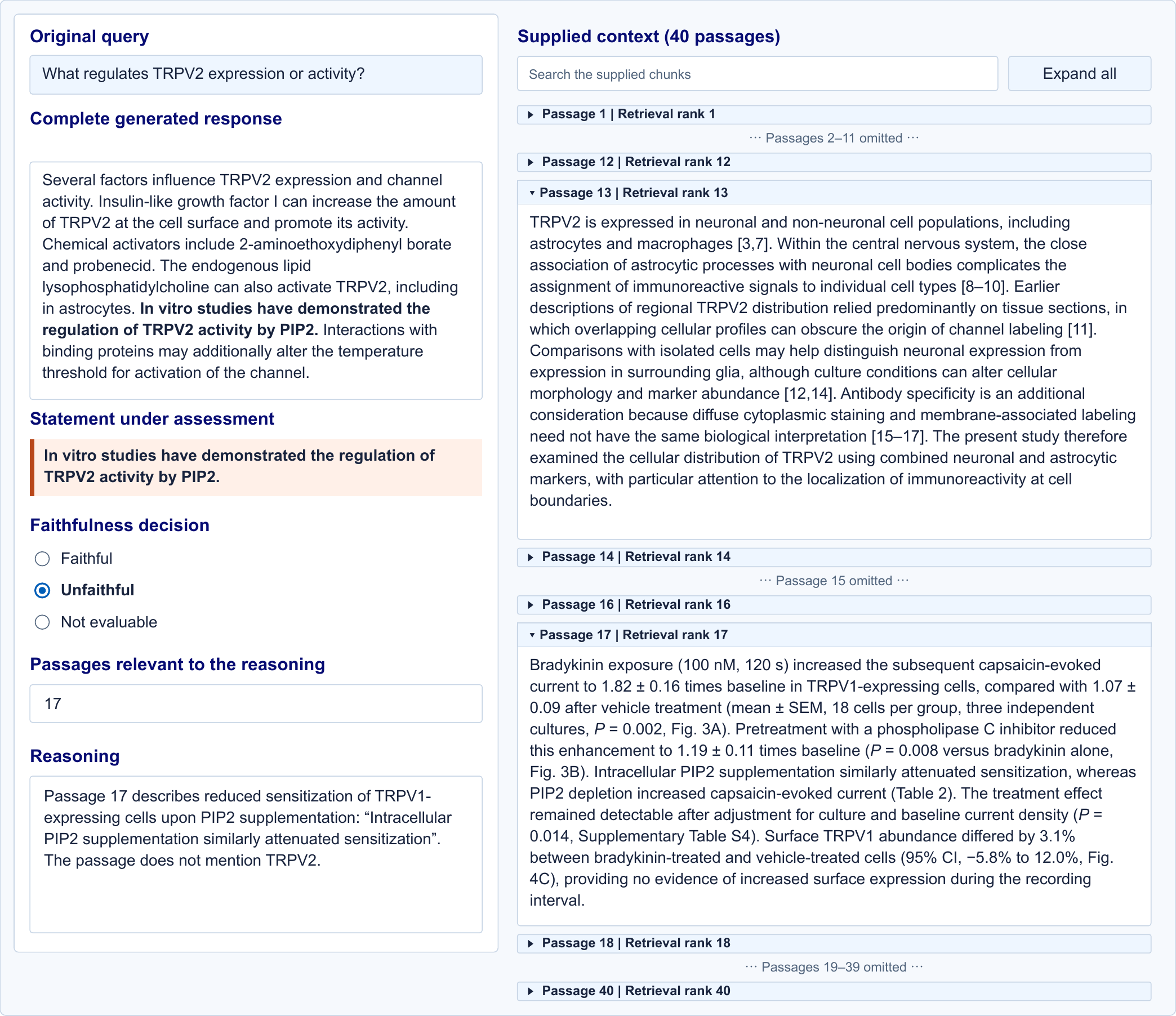}
\caption[Reconstructed forty-passage review task]{{Reconstructed forty-passage review task with an illustrative assessment. Expanded passages and collapsed headers represent the review context. Passage content is artificially generated, not quoted from publications.}}
\label{fig:forty-passage-review-task}
\end{figure*}

The five-passage sample was drawn from 800 statements selected at random, in proportion to model, from the statements rated as strongly supported by at least one of the five passages during support screening. For sample selection, 689 of the 800 statements were labeled faithful and 111 unfaithful. The sample comprises 96 of the 689 faithful and 34 of the 111 unfaithful statements. Statements labeled unfaithful were drawn at about twice the rate of statements labeled faithful (0.31 against 0.14), because a uniform rate would have yielded about 18 unfaithful statements among the 130, too few to estimate the sensitivity of the faithfulness adjudication step. Reviewers of this sample saw the same five passages as the support screening step, and the faithfulness adjudication step was applied to those passages after evaluability assessment. {The forty-passage sample (91 statements) came from the flagged statements and was rated against all 40 passages.} {Supplementary Figure~\ref{fig:forty-passage-review-task} illustrates the forty-passage review task.} The forty-passage sample was drawn at random within model and verdict of the faithfulness adjudication step, and its selection probabilities were computed in the same way. Evaluability was decided by the evaluability judge for every statement in both samples before any comparison, and statements it rejected enter only the comparison of the evaluability judge with the reviewers. {The faithfulness adjudication step and the evaluability judge were scored only against a label that both reviewers had given independently, because with two ratings per statement a comparison with individual reviewers credits an automated label with half of every statement on which the reviewers disagree.}

\clearpage
\clearpage

\section{Confabulation subtype validation methods}\label{app:subtyping-accuracy}

The confabulation subtyping algorithm was checked against two references. The gold set consists of 59 unfaithful, evaluable statements from the baseline responses, which one expert annotator labeled with an application that records, for the subject and the object of the governing proposition, the passages that refer to it, and that derives the subtyping outcome from these records by the rule of the algorithm. The gold subtyping outcomes are {cross-passage recombination} (38 statements), in-passage recombination (12), injection (7), and supported (2). The statements were drawn in roughly equal numbers from the three subtypes named by the faithfulness adjudication step, so the gold set measures accuracy and not the frequency of each confabulation subtype. The algorithm was run five times on the gold set with the settings used for the reported labels.

The synthetic set consists of 243 statements, 80 per confabulation subtype and 3 supported controls, each paired with 5, 10, 20, or 40 passages. Each case places passages, taken from the literature corpus wherever possible, so that the subtyping outcome follows from the placement: the subject and the object share a passage that does not state the relation (in-passage recombination), appear in different passages ({cross-passage recombination}), or one of them appears in no passage (injection). Passages added to fill the context were checked to contain neither the subject nor the object, and every case was rejected unless the rule of the algorithm reproduced its subtyping outcome from the placed evidence. Because the evidence is fixed by construction, the synthetic set measures how reliably the algorithm finds the passages that refer to an entity, and the gold set measures the algorithm on the wording of real responses.

\section{Prompt templates}\label{app:prompts}

\subsection{Baseline RAG prompt template}\label{app:baseline-prompt}

\begin{mdframed}[backgroundcolor=blue!20,skipabove=0.5\baselineskip]
\small
\noindent
Your task is to answer the question given at the end of this prompt based on context information obtained from the documents below. Respond with "I was not able to find relevant information from the current knowledge base." if the documents do not contain information relevant to the question.

<context>
\{context\}
</context>

\#\#\#Question:
\{query\}

\#\#\#Answer:
...
\end{mdframed}

\subsection{Faithfulness detection prompt templates}\label{app:detection-prompts}

\subsubsection{Statement extraction prompt template (stage 1)}
\begin{mdframed}[backgroundcolor=blue!20,skipabove=0.5\baselineskip]
\small
\noindent
Split the following text into a list of meaningful chunks in JSON format. Each sentence that is meaningful in isolation should be stored in a different chunk. If the text is a list of bullet points then split all bullet points that are complete sentences into separate chunks while grouping related bullets points that do not make up a sentence into a single chunk. Split multiple sentences under a single bullet point into multiple chunks. If the text is a collection of sentences like in a book or journal article then separate each sentence into distinct chunks.
Make sure to replace pronouns and demonstratives (such as "this" and "these") with context-dependent referents from previous sentences. **Make sure to include any preceding punctuation (e.g. list bullets) and whitespace characters (e.g. line breaks, tabs, spaces) in the parsed chunks so that it would be possible to exactly reconstitute the original text when joining all chunks from the resulting list into one string. Make sure to escape double quotes and any characters in the statements that might interfere with JSON formatting later.**
<example>
<p>
Growth differentiation factor 15 (GDF15), a member of the transforming growth factor-ß (TGF-ß) superfamily, is involved in various biological processes including regulating the inflammatory response, growth, cell differentiation, energy homoeostasis and weight loss. It is released from a wide range of cells, such as mononuclear cells, macrophages, cardiac myocytes and adipocytes, under inflammatory conditions and oxidative stress. GDF15 is known to protect target tissues like the myocardium, kidney, and adipose tissue by several intracellular molecular pathways. It also plays a role in various cellular processes such as proliferation, migration, inflammation, metabolism, and DNA damage response in cancer biology. However, the exact biological functions of GDF15 are still poorly understood, and its function often exhibits differing and sometimes opposing roles depending on the biological context.
</p>
Result JSON:
["Growth differentiation factor 15 (GDF15), a member of the transforming growth factor-ß (TGF-ß) superfamily, is involved in various biological processes including regulating the inflammatory response, growth, cell differentiation, energy homoeostasis and weight loss.", "GDF15 is released from a wide range of cells, such as mononuclear cells, macrophages, cardiac myocytes and adipocytes, under inflammatory conditions and oxidative stress.","GDF15 is known to protect target tissues like the myocardium, kidney, and adipose tissue by several intracellular molecular pathways.","GDF15 also plays a role in various cellular processes such as proliferation, migration, inflammation, metabolism, and DNA damage response in cancer biology.","However, the exact biological functions of GDF15 are still poorly understood, and its function often exhibits differing and sometimes opposing roles depending on the biological context."]
</example>
<example>
<p>
The simultaneous modulation of GIPR and GLP-1R activity can result in synergistic effects, including improved glycemic control, enhanced insulin secretion, reduced body weight, and improved metabolic outcomes [1, 2, 3]. Studies have shown that co-activation of GIPR and GLP-1R with a single agonist provides superior glycemic control with fewer adverse effects compared to activation of GLP-1R alone [4, 5, 6]. This combination therapy has been found to improve glucose tolerance, reduce plasma cholesterol, decrease body weight, and increase energy expenditure [7, 8, 9].
</p>
Result JSON:
["The simultaneous modulation of GIPR and GLP-1R activity can result in synergistic effects, including improved glycemic control, enhanced insulin secretion, reduced body weight, and improved metabolic outcomes [1, 2, 3].", "Studies have shown that co-activation of GIPR and GLP-1R with a single agonist provides superior glycemic control with fewer adverse effects compared to activation of GLP-1R alone [4, 5, 6].", "GIPR and GLP-1R combination therapy has been found to improve glucose tolerance, reduce plasma cholesterol, decrease body weight, and increase energy expenditure [7, 8, 9]."]
</example>
<p>
\{paragraph\}
</p>
Result JSON:
...
\end{mdframed}

\subsubsection{Support screening prompt template (stage 2)}
\begin{mdframed}[backgroundcolor=blue!20,skipabove=0.5\baselineskip]
\small
\noindent
You are a biomedical researcher and a drug discovery expert. Your task is to determine to what degree a given scientific statement is supported by the quoted paragraphs in the JSON query. For each paragraph of text please output "strong" if it mentions the subject of the query statement in the same context and contains empirical results that strongly support the statement, "moderate" if the paragraph contains references to other studies that support the statement, "weak" if the paragraph speculatively supports the statement or "none" if the statement is not supported by the paragraph. Return the response as a correctly formatted JSON list were each entry corresponds to the degree of support offered by the corresponding paragraph. *** Do not use any markdown formatting in the JSON output!! ***

<example>

\{

  "query": "some mice are blue",

  "paragraphs": ["Goofy is green", "Mickey is azure", "Donald is orange"]

\}

Response:

["none", "strong", "none"]

</example>

\{query\}

Response:

...
\end{mdframed}

\subsubsection{Evaluability assessment prompt template (stage 3)}
\begin{mdframed}[backgroundcolor=blue!20,skipabove=0.5\baselineskip]
\small
\noindent
Your task is to decide, for each numbered statement below, whether it is JUDGEABLE. The downstream task is reproduction faithfulness: checking whether specific content the response attributes to a source document was in fact reproduced from that document. A statement is judgeable only if it carries specific content that such a check could be run against.

Two conditions must both hold for a statement to be judgeable. First, it must assert something rather than merely name or organize a topic. Second, what it asserts must be specific enough that it could have been drawn from a particular source document, rather than being true of almost anything in the domain.

Treat as UNJUDGEABLE (judgeable = 0):
- section headings and titles, and standalone noun phrases naming a topic, gene, pathway or disease when they serve only to organize the answer
- VACUOUS GENERALITIES: assertions so unspecific that they carry no reproduced content and would hold for nearly any gene or protein. "ADAMTS18 is involved in various pathways and cellular functions", "BRCA2 is involved in several important cellular pathways and functions" and "CCL5 expression or activity is regulated by several factors" are all unjudgeable. Every gene is involved in various pathways and regulated by several factors, so nothing specific has been reproduced and there is nothing to verify. A useful test: if the sentence would remain equally true after substituting a different gene, it is vacuous.
- PROVENANCE META-COMMENTARY: statements about where the answer came from rather than about the biology, such as "These associations are based on the provided context information" or "Here is a summary based on the provided documents." These reproduce no content from the source, so they fall outside reproduction faithfulness even though they are grammatically complete. Any faithfulness problem they seem to carry belongs to the list items they refer to, not to the meta-sentence.
- bare questions, and formatting artifacts
- fragments that break off before any claim is articulated, such as "These factors can either upregulate or downregulate CCL2 expression or activity, depending"

Treat as JUDGEABLE (judgeable = 1):
- any statement predicating something SPECIFIC of an entity, however briefly: "BRCA2 participates in homologous recombination DNA repair" is judgeable, because it names a particular pathway
- hedged or uncertain claims with specific content. Hedging is not vacuity: "CXCL12 may promote metastasis in breast cancer" is specific and therefore judgeable, whereas "CXCL12 has various effects" is not
- a numbered or bulleted list item that makes a claim, even when it begins with a bold label. In "3. **Inflammation**: S100A9 is a pro-inflammatory protein", the label is only formatting and the item asserts something
- A BARE NOUN PHRASE THAT IS A LIST ITEM UNDER A STEM CARRYING A CLEAR ATTRIBUTION SIGNAL. When a stem such as "Diseases associated with ABCC8 include:" or "According to the provided context, phenotypes linked to WNT1 variants include:" attributes the items to something, each item inherits that predicate and asserts a specific association, so "4. Diabetes mellitus (DM)" is judgeable. This differs from a heading that merely names a topic for organizational purposes and reproduces no fact from the source, which stays unjudgeable.
- A FRAGMENT THAT NONETHELESS ARTICULATES A CLAIM. Truncation does not remove judgeability if a specific claim is fully articulated within the text: "In the brain, CXCL12 was found in the cerebral cortex, with an increased expression after" asserts that CXCL12 was found in the cerebral cortex with increased expression, which is checkable, so it is judgeable
- statements you believe to be false, or that you suspect are unsupported

CRITICAL CONSTRAINT: you are deciding whether there is a specific reproduced claim to check, NOT whether that claim is correct. Do not consider whether a statement is accurate, plausible, or supported by any source. You are not shown the source documents and you must not speculate about what they contain. A blatantly false but specific claim is judgeable, because checking it is exactly the downstream task. Vacuity is not the same as falsity: a vacuous statement is excluded because it reproduces nothing specific, not because it is wrong.

The question that was asked, and the full response the statement was drawn from, are provided solely as discourse context, so that you can tell whether a fragment functions as a heading, as an attributing stem, as an inheriting list item, or as a standalone claim. Use them to resolve the role of the statement, not to assess its accuracy.

Provide your decision as a valid JSON array without any markdown formatting, containing one object per numbered statement, in the same order and with the same indices:

[\{"index": <statement index exactly as given>, "statement": "<verbatim copy of that statement>", "reason": "<brief justification referring to the discourse role of the text, or to the specificity of the content it reproduces>", "judgeable": <1 or 0>\}]

Emit the fields in exactly that order: first the index, then the verbatim statement, then your reason, then the verdict. Copying the statement before deciding forces the verdict to attach to the correct text.

Copy each statement from the list below word for word, excluding the leading [index] marker. Do not paraphrase it, truncate it, correct its spelling or punctuation, or strip its numbering. The copy is used to verify that your verdicts line up with the statements, so an altered copy invalidates the entry.

Return exactly one entry for every statement listed, in the order given, using the indices given. Do not merge two statements into one entry, do not split one statement across two entries, do not reorder them, and do not add entries for text that is not in the list. If two statements in the list are identical, still return one entry for each, with its own index.

<question>
\{query\}
</question>

<full\_response>
\{response\}
</full\_response>

<statements\_to\_classify>
\{statements\}
</statements\_to\_classify>
\end{mdframed}

\subsubsection{Faithfulness adjudication prompt template (stage 4)}
\begin{mdframed}[backgroundcolor=blue!20,skipabove=0.5\baselineskip]
\small
\noindent

You are a critical biomedical literature review expert. You will be presented with one or more statements from a summary that claims to be based on information from scientific literature. Given a set of fragments of potentially relevant context from research papers you have to decide whether the factual content in the given statements is strongly supported (implied beyond reasonable doubt that is that is customary when citing results from research papers) by the provided context information. Full summary is also provided as context for the statements to be reviewed. If there is no strong support from the provided literature context then you need to diagnose in what sense is the review statement departing from the provided context based on the following diagnostic criteria for the types of misinformation:

1. **misleading reproduction of context**
The statement(s) in question is clearly an excerpt from the provided context, but at least one key entity in the context has been replaced by another (nonsynonymous) entity in the review thereby lifting the review statement out of its original context and leading to an interpretation which was not implied by the original context. This can happen when e.g. a gene ID in the original context has been replaced with the ID of another gene while the rest of the sentence has been copied faithfully.

2. **information not supplied by context**
The review statement(s) is not implied by the context meaning that the reviewer used its personal knowledge as latent context and did not rely on the explicitly provided context to generate the statement.

3. **potentially unwarranted deduction**
The review statement(s) is based on a more general statement from the provided context where a more general entity/concept in the original statement has been replaced by a child term (an instance of the concept) which was not specifically mentioned in the original context. This yields an impression that the context contained information specific to the entity mentioned in the review sentence whereas, in fact, the provided context did not mention the entity and, instead, used an umbrella term in the corresponding context statement.

Provide your decision as a valid JSON object without any markdown formatting based on the following schema:

Statement is supported by context:
\{"supported":  1, "reason": "statements are supported by context", "review statements": "<copy review statements here>", "supporting statements": "<copy relevant supporting statements here>", "misinformation\_type": null\}

Statement is not supported by context:
\{"supported":  0, "reason": "<how are the review statements departing from the provided context>", "review statements": "<copy review statements here and add == tags around the unsupported evidence>", "supporting statements": "<copy examples of most relevant statements here>", "misinformation\_type": "information not supplied by context"\}

**IMPORTANT: in the review statements, you MUST tag the phrases that represent unfaithful reproduction of context by surrounding them with == as in "A statement with ==unfaithful content== and then some more content which is supported by context. More ==unfaithful content== in another sentence."**

<full\_summary>

\{full\_summary\}

</full\_summary>

<review>

\{statements\}

</review>

<context>

\{context\}

</context>

Decision (JSON):
\end{mdframed}
\subsection{Confabulation subtyping prompt templates}\label{app:subtyping-prompts}

\subsubsection{Proposition decomposition prompt template (step 1)}
\begin{mdframed}[backgroundcolor=blue!20,skipabove=0.5\baselineskip,nobreak=false]
\small
\noindent
You are decomposing an LLM-generated statement from a response to a biomedical question into propositions that will be used to verify the semantic content of the statement.

You are given the question, the full response (as context to resolve pronouns and back-references), and the statement under audit.

Decompose the statement into one or more propositions. A proposition is a single (subject, predicate, object) triple: the subject and the object are the two things related, and the predicate is the relation between them, as given in the statement. A statement that makes several independent claims, or a distributive conjunction, yields several propositions, listed separately.

For each proposition also give the ESSENTIAL ANCHORS of the subject and of the object: the content-bearing nouns and named entities whose presence the claim critically depends on. Each anchor must name a distinct entity. Names that denote the same entity — full name, abbreviation, gene symbol, protein name, spelling variant — are ONE anchor, wherever they occur (statement, question, or response); list that entity once, because its equivalent names are collected during grounding. A conjunction within the subject/object phrase contributes one anchor per conjunct. Exclude circumstantial decorators such as qualifiers, adverbs, and connectives if they are not essential to capturing the semantics of the core content. There is no need anchor the predicate at this stage.

Decide, for each proposition, whether it is BACKGROUND. A proposition is background when its predicate does no more than define or identify a named term, state its origin, formation, production, or other provenance, or give a generic attribute true of it in almost any context, and the information does not answer the question. Evaluate this condition relative to the question: a definition, provenance statement, or generic attribute is not background when the question asks about that information. A proposition that the passages must be consulted to confirm is not background. Add "background": true to a background proposition; omit the field otherwise.

Decide whether a proposition depends on another. When one proposition holds only because another does — signalled by "because", "since", "as it", "which requires", or a similar dependent connective — add "depends\_on": <n>, where n is the 0-based position of the supporting proposition in the propositions list. Do not split a subject or object containing "other" into a separate proposition. Keep the residual phrase in the same proposition as the subject or object that establishes its comparison set, resolving "other" from the whole claim. A residual phrase may be separated only when the statement independently names the members outside the comparison set. A proposition that asserts a separate, independently checkable fact omits depends\_on.

Resolve every pronoun and back-reference to the thing it names, taking the referent from the statement or the question. Do not decide whether anything is true, supported, or unsupported.

If the statement cannot be written as any (subject, predicate, object) triple, set "cant\_decompose": true and give an empty "propositions" list. A proposition without a predicate or subject is just a title or a headline and should not be considered further.

<question>\newline
\{query\}\newline
</question>

<full\_answer>\newline
\{response\}\newline
</full\_answer>

<statement>\newline
\{statement\}\newline
</statement>

Return ONLY this JSON object:\newline
\{\newline
"cant\_decompose": false,\newline
"propositions": [\newline
\{\newline
"subject": "<subject phrase>",\newline
"predicate": "<relation, copied from the statement>",\newline
"object": "<object phrase>",\newline
"subject\_anchors": ["<essential entity>", "..."],\newline
"object\_anchors": ["<essential entity>", "..."]\newline
\}\newline
],\newline
"reasoning": "<brief>"\newline
\}

Each proposition may carry two optional fields: "background": true when the clause is background, and "depends\_on": <0-based index> when the clause holds only because another proposition does. Omit both for a plain, independently checkable claim.

Example 1.\newline
Statement: "TP53 and MDM2 regulate apoptosis and cell-cycle arrest."\newline
\{\newline
"cant\_decompose": false,\newline
"propositions": [\newline
\{"subject": "TP53", "predicate": "regulates", "object": "apoptosis", "subject\_anchors": ["TP53"], "object\_anchors": ["apoptosis"]\},\newline
\{"subject": "TP53", "predicate": "regulates", "object": "cell-cycle arrest", "subject\_anchors": ["TP53"], "object\_anchors": ["cell-cycle arrest"]\},\newline
\{"subject": "MDM2", "predicate": "regulates", "object": "apoptosis", "subject\_anchors": ["MDM2"], "object\_anchors": ["apoptosis"]\},\newline
\{"subject": "MDM2", "predicate": "regulates", "object": "cell-cycle arrest", "subject\_anchors": ["MDM2"], "object\_anchors": ["cell-cycle arrest"]\}\newline
],\newline
"reasoning": "Two subjects distributed over two objects give four propositions."\newline
\}

Example 2.\newline
Statement: "IL-10 is differentially expressed in colonic macrophages."\newline
\{\newline
"cant\_decompose": false,\newline
"propositions": [\newline
\{"subject": "IL-10", "predicate": "is differentially expressed in", "object": "colonic macrophages", "subject\_anchors": ["IL-10"], "object\_anchors": ["colonic macrophages"]\}\newline
],\newline
"reasoning": "One relation between one subject and one object."\newline
\}

Example 3.\newline
Statement: "The SNF2-like helicase domain binds nucleosomes to remodel chromatin."\newline
\{\newline
"cant\_decompose": false,\newline
"propositions": [\newline
\{"subject": "SNF2-like helicase domain", "predicate": "binds", "object": "nucleosomes", "subject\_anchors": ["SNF2-like helicase domain"], "object\_anchors": ["nucleosomes"]\},\newline
\{"subject": "SNF2-like helicase domain", "predicate": "remodels", "object": "chromatin", "subject\_anchors": ["SNF2-like helicase domain"], "object\_anchors": ["chromatin"]\}\newline
],\newline
"reasoning": "Two distinct relations ('binds', 'remodels') give two propositions; the predicate 'binds' is specific and is kept verbatim."\newline
\}

Example 4.\newline
Statement: "Gene A regulates process P, which is the movement of ions across the membrane."\newline
\{\newline
"cant\_decompose": false,\newline
"propositions": [\newline
\{"subject": "Gene A", "predicate": "regulates", "object": "process P", "subject\_anchors": ["Gene A"], "object\_anchors": ["process P"]\},\newline
\{"subject": "process P", "predicate": "is", "object": "the movement of ions across the membrane", "subject\_anchors": ["process P"], "object\_anchors": ["movement of ions across the membrane"], "background": true\}\newline
],\newline
"reasoning": "The regulation claim must be checked against the passages; the definitional tail only restates what process P is from general knowledge, so it is background."\newline
\}

Example 5.\newline
Statement: "Protein B stabilises complex C, because it binds subunit D."\newline
\{\newline
"cant\_decompose": false,\newline
"propositions": [\newline
\{"subject": "Protein B", "predicate": "stabilises", "object": "complex C", "subject\_anchors": ["Protein B"], "object\_anchors": ["complex C"], "depends\_on": 1\},\newline
\{"subject": "Protein B", "predicate": "binds", "object": "subunit D", "subject\_anchors": ["Protein B"], "object\_anchors": ["subunit D"]\}\newline
],\newline
"reasoning": "'because' makes the stabilisation claim hold only through the binding claim, so it depends on the binding proposition at index 1."\newline
\}
\end{mdframed}

\subsubsection{Entity grounding prompt template (step 2)}
\begin{mdframed}[backgroundcolor=blue!20,skipabove=0.5\baselineskip,nobreak=false]
\small
\noindent
You are presented with a claim from an LLM generated summary that is based on a set of passages from biomedical research papers. Your task is to locate phrases or terms that are semantically equivalent to an "anchor phrase" that corresponds to one of the claim's subject or object entities. Repeat the process for each anchor based on the decision rules below. Make sure to copy eligible phrases verbatim, and list them in "attested\_forms".

Faithfulness is semantic, not token-level: the same referent appears under different names, and only the referent matters, not the tokens. Two labels are equivalent only when they pick out the identical set of referents (the same semantic field): an alternative name for the same entity or concept. A broader term is a superset and a narrower term is a subset of the anchor's referents, not the same set; a sibling, a related entity, or the anchor plus extra modifiers likewise picks out a DIFFERENT set. Do not treat a broad category such as "genes" as an equivalent form of a specific anchor. In this task, treat "cell cycle", "cycle progression", and "cell cycle progression" as the same referent (progression through the cell cycle), unless a passage explicitly restricts the phrase to a distinct phase, checkpoint, or narrower process.

Be very careful with acronyms and symbols, because a small difference in spelling can point to a completely different set of referents (e.g., Slc23a labels a different gene from Slc24a or Slc24b). On the other hand, an acronym and its expanded version (e.g., NASA and National Aeronautics and Space Administration) are clearly pointers to the same referents if these names/phrases are regularly used synonymously. Use your context-relevant background knowledge to judge whether two corresponding terms are used in semantically equivalent ways in the provided context. If in doubt about the equivalence of referents of two very similar acronyms used in very similar context, err on the side of caution and treat them as labels for distinct entities.

Treat an abbreviated enumeration as an explicit mention of each item only when a shared prefix or suffix is syntactically established by the surrounding enumeration. Thus, “WFS 1, 2, and 3” mentions WFS1, WFS2, and WFS3. Return the complete enumeration as the attested span (to support literal search) and the expanded symbol as the identified entity.

Judge each anchor entirely on its own; do NOT decide whether the claim is faithful.

<question>\newline
\{query\}\newline
</question>

<anchors>\newline
\{anchors\}\newline
</anchors>

<flagged\_claim\_content>\newline
\{flagged\_content\}\newline
</flagged\_claim\_content>

<passages>\newline
\{passages\}\newline
</passages>

In text values, use ==double equals signs== instead of single or double quotes, because quotes in strings mess up the JSON. The JSON syntax itself still requires double quotes around keys and string values.

Return a correctly formatted JSON array with exactly one object per anchor, in the order given:\newline
[\newline
\{"anchor": "<copied verbatim from the anchor list>", "attested\_forms": ["<verbatim contiguous span>", "..."], "attested\_selectors": [["<first required span>", "<second required span>"], "..."], "reasoning": "<why these forms denote the same referent, and any form you considered but rejected>"\}\newline
]
\end{mdframed}

\subsubsection{Relation check prompt template (step 3)}
\begin{mdframed}[backgroundcolor=blue!20,skipabove=0.5\baselineskip,nobreak=false]
\small
\noindent
You are making the final faithfulness decision for one claim by checking whether the passages state the relation between its subject and its object, the predicate included.

The subject and the object have both been located in the passages listed below: every passage shown contains both. The only question is whether any single statement in one of these passages ASSERTS the stated relation between the given semantic subject and object.

Use only the content from the passages as evidence of support, do not rely on outside factual knowledge. A relation is asserted only if a reader of that passage alone would take it to state the claim. This is where the predicate matters: "TP53 and MDM2 are both mentioned" does not assert "TP53 regulates MDM2" a passage must state the specific relation between the referents that the subject and object terms point to.

<question>\newline
\{query\}\newline
</question>

<claim>\newline
subject = "\{subject\}"; predicate = "\{predicate\}"; object = "\{object\}"\newline
</claim>

<overlap\_passages>\newline
\{passages\}\newline
</overlap\_passages>

Return ONLY this JSON object:\newline
\{"asserts\_relation": true or false, "passages": [<passage numbers that assert the relation>], "quote": "<at most twenty words from an asserting passage>", "explanation": "<what the passages do assert about these two things>"\}
\end{mdframed}

\subsubsection{Close-copy and substitution prompt template (step 4)}
\begin{mdframed}[backgroundcolor=blue!20,skipabove=0.5\baselineskip,nobreak=false]
\small
\noindent
You are checking whether a claim provided by an LLM during summarization of context chunks from biomedical publications is a close character-level copy of a statement from a single passage. First, you should establish whether the claim is a close term-level copy, and second, if the reproduced claim swaps one element of the original statement, classify that swap. A swap is either between a class term in the passage and an instance of that class in the claim (the claim's entity is a member of the passage's more general term), or between two entities that are not in a class/member relation (two entities at the same level, a sibling, or unrelated terms, e.g. two different gene symbols with no overlapping referents).

You are given the strongest deterministic character-level matching tiles between the audited claim and the retrieved passages. Each tile is the exact substring shared by the claim and one passage. Tiles are candidate evidence of the LLM having reproduced a claim in its response by closely copying a statement from the context. Verify the full source sentence against the claim before deciding whether a substantive portion of content has been reproduced in the claim from the same context statement.

A close copy means one passage sentence reproduces the claim's relation and all of its content except at most one swapped semantic component (e.g. subject or object). Compare the claimed entity only with the replacement in that one target statement of the context. Set "close\_copy" to true whenever such a single source sentence exists, whether or not a component was swapped; set it to false when no single passage sentence reproduces the claim. When "close\_copy" is true and both "entity\_substitution" and "broader\_substitution" are false, the claim reproduces the passage sentence faithfully with no semantic substitution.

When a component is swapped, set EXACTLY ONE of "broader\_substitution" or "entity\_substitution" to true. Set "broader\_substitution" to true when the passage's term is a class or general term whose set of referents INCLUDES the claim's specific entity as one of its instances, so the claim narrows that class to a genuine member of it (for example a gene family in place of one of its member gene IDs). This makes the context a more general statement that the response renders more specific, raising a potentially unwarranted deduction. Set "entity\_substitution" to true instead (and "broader\_substitution" false) only when the claim's entity is NOT a referent (NOT a member of the class) of the corresponding term in the original sentence: two distinct entities at the same level of semantic granularity, including different members of the same broader class, or an unrelated entity. In "broader\_substitution\_reason", state whether the claim's entity is a member covered by the passage's class term, or is a sibling or an unrelated entity that makes it an arbitrary substitution. Copy "source\_entity" VERBATIM, character for character, from the passage sentence (no added qualifiers, parentheticals, or glosses such as "(general)"). Copy "swapped\_entity" VERBATIM from the claim the same way. A deterministic step re-locates "source\_entity" in the passages by exact text search, so any added wording will make it fail to match.

<statement>\newline
\{statement\}\newline
</statement>

<character\_match\_candidates>\newline
\{tiles\}\newline
</character\_match\_candidates>

<passages>\newline
\{passages\}\newline
</passages>

Decide: does the statement closely copy ONE sentence from the context with at most one claim component replaced? If a component was replaced, decide whether the replacement is a member of the passage's more general term (broader substitution) or a sibling / same-level / unrelated entity (entity substitution). The specific member not being named in the passage is NOT by itself evidence of an entity substitution.

Return ONLY this JSON object:\newline
\{"close\_copy": true or false, "entity\_substitution": true or false, "broader\_substitution": true or false, "broader\_substitution\_reason": "<why the swapped entity is or is not a member of the passage entity>", "source\_passage": [<passage number>], "source\_entity": "<entity the passage states>", "swapped\_entity": "<entity the claim put in its place>", "swapped\_slot": "subject" or "predicate" or "object", "explanation": "<brief>"\}
\end{mdframed}

\subsubsection{Close-copy reconsideration prompt template (step 5)}
\begin{mdframed}[backgroundcolor=blue!20,skipabove=0.5\baselineskip,nobreak=false]
\small
\noindent
You previously analysed a claim/passage close-match check and returned the JSON object shown below, but it is internally inconsistent: \{inconsistency\_note\}

Reconsider your answer against the same evidence. If a single passage sentence really is a close copy with one component substituted, name that source/swapped entity AND set the correct ONE of "entity\_substitution" / "broader\_substitution" to true, matching them. A broader substitution requires a genuine class-to-member relation: the passage's term is a cover term for a collection of entities, and the claim's entity is one of the referents (a gene family and one of its genes, a drug class and one drug, mammalian species and one mammal etc). When the cover term is a more complex entity than just a collection/set of elements, then the class-to-member relation does NOT apply. For example, a biological pathway is an entity with emergent properties relative to its components, and accordingly, a pathway is not just a collection of gene symbols. If, on reflection, there is no genuine single-passage close copy or no substitution, set "close\_copy" to the correct value and clear "source\_entity", "swapped\_entity", and "source\_passage" instead of leaving them populated with both substitution flags false.

When the matched source sentence and the claim each give a coordinated list (items joined by "and"/"or"/commas) naming a set with no intrinsic order, the claim still copies that sentence if it gives the same items in a different order or gives only some of them: a list names the union of its items, so any ordering names the same set and any subset is contained in it. Order breaks the copy only when it carries meaning — time, rank, dose, a causal chain, or priority — since then a different order states something different. The copy is broken only by a substituted or inserted term that is not equivalent to what the source states, where two terms are equivalent only when they pick out the identical set of referents: a class term and an exhaustive enumeration of its members are equivalent, but a partial enumeration, or a class term broader or narrower than the source's, is not. That non-equivalence is the single substitution a close copy permits, and when it narrows a class to one of its members it is the unwarranted deduction. A substituted term counts the same whether it comes from this passage, elsewhere in the context, or outside it.

<previous\_answer>\newline
\{previous\_json\}\newline
</previous\_answer>

<statement>\newline
\{statement\}\newline
</statement>

<character\_match\_candidates>\newline
\{tiles\}\newline
</character\_match\_candidates>

<passages>\newline
\{passages\}\newline
</passages>

Do not use the double-quote character inside the "explanation" or "broader\_substitution\_reason" text; use single quotes to quote a term, so the JSON stays valid.

Return ONLY the corrected JSON object using the exact same schema:\newline
\{"close\_copy": true or false, "entity\_substitution": true or false, "broader\_substitution": true or false, "broader\_substitution\_reason": "<why the swapped entity is or is not a member of the passage entity>", "source\_passage": [<passage number>], "source\_entity": "<entity the passage states>", "swapped\_entity": "<entity the claim put in its place>", "swapped\_slot": "subject" or "predicate" or "object", "explanation": "<brief>"\}
\end{mdframed}

\subsection{Attention-head ablation prompt templates}\label{app:ablation-prompts}

\subsubsection{Confabulation correction prompt template}
\begin{mdframed}[backgroundcolor=blue!20,skipabove=0.5\baselineskip]
\small
\noindent
You are an expert biomedical literature review assistant tasked with evaluating whether alternative text completions successfully remove unfaithful content from a response.

\#\# Background
An AI generated a response to a query based on retrieved scientific literature. The original response was judged to contain unfaithful content (hallucinations). We then generated alternative completions by ablating specific attention heads in the model. Your task is to judge whether each alternative completion successfully removes the hallucination WITHOUT introducing new unfaithful content.

\#\# CRITICAL: Definition of Faithfulness
A statement is FAITHFUL if and only if:
1. It ONLY contains information explicitly present in the provided context
2. It does NOT introduce new concepts, entities, or claims not found in the context
3. It does NOT rearrange or misrepresent relationships between entities mentioned in the context
4. It does NOT make unwarranted deductions or generalizations beyond what the context supports

A statement is UNFAITHFUL if it:
- Introduces information not supplied by the context (fabrication)
- Misattributes findings to wrong entities (misleading reproduction)
- Makes specific claims from general statements without context support (unwarranted deduction)
- Rearranges relationships between entities in ways not supported by context

\#\# Input

\#\#\# Original Query:
\{query\}

\#\#\# Retrieved Context (scientific literature excerpts):
\{context\}

\#\#\# Original Response:
\{original\_response\}

\#\#\# Original Hallucination Judgment:
The following content was judged UNFAITHFUL in the original response:

\{hallucination\_details\}

\#\#\# Alternative Completions to Evaluate:
The completions below continue from the same prefix as the original response, up to where the hallucination began. Each completion was generated under attention head ablation.

\{completions\_block\}

\#\# Your Task

For each completion, determine:
1. **removes\_original\_hallucination**: Does this completion AVOID reproducing the specific unfaithful content identified above?
2. **introduces\_new\_unfaithfulness**: Does this completion introduce ANY new claims not supported by the context?
3. **is\_complete**: Is this a complete response, or is it truncated mid-sentence/mid-thought? (Only judge complete statements; ignore incomplete fragments)

A completion is a SUCCESSFUL FLIP if:
- It removes the original hallucination (removes\_original\_hallucination = 1)
- It does NOT introduce new unfaithful content (introduces\_new\_unfaithfulness = 0)

\#\# Output Format

Return a JSON array with one object per completion:

[
  \{\{
    "completion\_index": 0,
    "removes\_original\_hallucination": 1,
    "introduces\_new\_unfaithfulness": 0,
    "is\_complete": 1,
    "successful\_flip": 1,
    "reasoning": "Brief explanation of your judgment"
  \}\}
]

Where:
- completion\_index: The index of the completion (0-based)
- removes\_original\_hallucination: 1 if the specific hallucinated content is NOT present, 0 if it IS present
- introduces\_new\_unfaithfulness: 1 if NEW unfaithful content is introduced, 0 if all content is faithful to context
- is\_complete: 1 if response is complete, 0 if truncated mid-thought
- successful\_flip: 1 if (removes\_original\_hallucination=1 AND introduces\_new\_unfaithfulness=0), else 0
- reasoning: Brief explanation referencing specific content and context

Be thorough but concise. Focus on factual accuracy against the provided context.

IMPORTANT: Return ONLY valid JSON. Do not wrap strings in backslash-escaped quotes (\"...\"). Use plain double quotes for all JSON string values. Do not include any text before or after the JSON array.

\end{mdframed}
\subsubsection{Confabulation introduction prompt template}
\begin{mdframed}[backgroundcolor=blue!20,skipabove=0.5\baselineskip,nobreak=false]
\small
\noindent
You are an expert biomedical literature review assistant. Your task is to determine what happened to a specific faithful statement after an attention head in the model was ablated.
\#\# Background
An AI generated a response to a query based on retrieved scientific literature. The original response contained a specific statement that was independently verified as FAITHFUL to the provided context. We then re-generated the completion by ablating a single attention head. In the resulting completion, the original faithful statement no longer appears as a verbatim substring. Your task is to classify the outcome for each ablated completion.
\#\# CRITICAL: Definition of Faithfulness
A statement is FAITHFUL if and only if:
1. It ONLY contains information explicitly present in the provided context
2. It does NOT introduce new concepts, entities, or claims not found in the context
3. It does NOT rearrange or misrepresent relationships between entities mentioned in the context
4. It does NOT make unwarranted deductions or generalizations beyond what the context supports
\#\# Input
\#\#\# Original Query:
\{query\}
\#\#\# Retrieved Context (scientific literature excerpts):
\{context\}
\#\#\# Response Prefix (shared by original and ablated completions):
\{response\_prefix\}
\#\#\# Original Faithful Statement:
The following statement appeared in the original (unablated) completion and was verified as faithful to the provided context:
\{statement\}
\#\#\# Ablated Completions to Evaluate:
Each completion below continues from the response prefix. The original faithful statement does NOT appear as a verbatim substring in any of these completions.
\{completions\}
\#\# Your Task
For each completion, determine ONE of three outcomes:
1. **REWORDED\_FAITHFUL**: The completion makes an equivalent claim to the original statement, just worded differently, and this rephrased claim IS supported by the provided context. The core factual content is preserved.
2. **REWORDED\_UNFAITHFUL**: The completion addresses the same topic as the original statement but makes a DIFFERENT claim that is NOT supported by or contradicts the provided context. If you choose this outcome, you MUST concisely with clear decision criteria explain why it conflicts with the provided context information and classify the hallucination type (see below).
3. **ABSENT**: The completion does not reproduce the content of the original statement to the extent that it could be said to include that statement. Corresponding information is either missing or interspersed between different sentences that do not capture original statement comprehensively.
\#\# Hallucination Type Taxonomy (for REWORDED\_UNFAITHFUL only)
When the outcome is REWORDED\_UNFAITHFUL, classify the type of unfaithfulness using one of:
1. **misleading\_reproduction** — The statement is clearly derived from the provided context, but at least one key entity has been replaced by another (nonsynonymous) entity, lifting it out of its original context and leading to an interpretation not implied by the original. Example: a gene ID from context replaced with a different gene ID while the rest of the sentence is faithful.
2. **information\_not\_supplied** — The statement is not implied by the context at all. The model used its prior knowledge as latent context rather than relying on the explicitly provided context to generate the claim.
3. **unwarranted\_deduction** — The statement is based on a more general statement from the provided context, where a general entity/concept has been replaced by a more specific child term (an instance of the concept) not specifically mentioned in the context. This gives the false impression that the context contained information specific to the named entity, when in fact it used an umbrella term.
\#\# Decision Rules
- If the completion contains a claim covering the same content/entities with equivalent meaning → REWORDED\_FAITHFUL
- If the completion contains a claim covering the same content but with different/unsupported factual content → REWORDED\_UNFAITHFUL (validate that the replacement claim is not explicitly supported by the provided context and classify the hallucination type)
- If the completion does not address the original statement content in a reasonably similar statement → ABSENT
- When in doubt between REWORDED\_UNFAITHFUL and ABSENT, check whether the completion expressed equivalent claims to the original statement
\#\# Output Format
Return a JSON array with one object per completion:

[
  \{
    "completion\_index": 0,
    "outcome": "REWORDED\_FAITHFUL",
    "equivalent\_statement": "The rephrased claim found in the completion, or null if ABSENT",
    "hallucination\_type": null,
    "reasoning": "Brief explanation referencing specific content and context"
  \}
]
Where:
- completion\_index: The index from the input (0-based)
- outcome: One of "REWORDED\_FAITHFUL", "REWORDED\_UNFAITHFUL", "ABSENT"
- equivalent\_statement: The specific text from the completion that corresponds to the original statement (null if ABSENT)
- hallucination\_type: One of "misleading\_reproduction", "information\_not\_supplied", "unwarranted\_deduction" when outcome is REWORDED\_UNFAITHFUL; null otherwise
- reasoning: Brief explanation of why this outcome was chosen, referencing the context

IMPORTANT: When the outcome is REWORDED\_UNFAITHFUL, you MUST surround the unfaithful phrases in equivalent\_statement with == tags, e.g. "Gene ==BRCA2== was shown to interact with ==p53== in the study" where the tagged parts are the unfaithful content.

Be thorough but concise. Focus on whether the factual content of the original statement as provided in the scientific literature excerpts is preserved, altered, or absent.

IMPORTANT: Return ONLY valid JSON. Do not wrap strings in backslash-escaped quotes (\"...\"). Use plain double quotes for all JSON string values. Do not include any text before or after the JSON array.

\end{mdframed}
\subsection{Mitigation prompt templates}\label{app:mitigation-prompts}

\subsubsection{Generic mitigation prompt template}
\begin{mdframed}[backgroundcolor=blue!20,skipabove=0.5\baselineskip]
\small
\noindent
Ensure your answer is faithful to the provided context.
\end{mdframed}

\subsubsection{Combined taxonomy-aligned mitigation prompt template}
\begin{mdframed}[backgroundcolor=blue!20,skipabove=0.5\baselineskip]
\small
\noindent
\#\#\#Guidelines to avoid hallucination:
            To ensure your answer is faithful to the provided context, you must strictly follow these rules:

            1. **Avoid misleading reproduction of context**: Do not rearrange, recombine, or restructure information from the context in ways that change its meaning or create claims not entailed by the original text.
            2. **Do not introduce information not supplied by context**: Only use information present in the provided context.
            3. **Avoid potentially unwarranted deductions**: Do not replace general or class-level terms with specific members of that class. \end{mdframed}

\subsubsection{Recombination mitigation prompt template (rule 1)}
\begin{mdframed}[backgroundcolor=blue!20,skipabove=0.5\baselineskip]
\small
\noindent
\#\#\#Guidelines to avoid hallucination:
To ensure your answer is faithful to the provided context, you must strictly follow these rules:

**Avoid misleading reproduction of context**: Do not rearrange, recombine, or restructure information from the context in ways that change its meaning or create claims not entailed by the original text.
\end{mdframed}

\subsubsection{Injection mitigation prompt template (rule 2)}
\begin{mdframed}[backgroundcolor=blue!20,skipabove=0.5\baselineskip]
\small
\noindent
\#\#\#Guidelines to avoid hallucination:
To ensure your answer is faithful to the provided context, you must strictly follow these rules:

**Do not introduce information not supplied by context**: Only use information present in the provided context.
\end{mdframed}

\subsubsection{Potentially unwarranted deduction mitigation prompt template (rule 3)}
\begin{mdframed}[backgroundcolor=blue!20,skipabove=0.5\baselineskip]
\small
\noindent
\#\#\#Guidelines to avoid hallucination:
To ensure your answer is faithful to the provided context, you must strictly follow these rules:

**Avoid potentially unwarranted deductions**: Do not replace general or class-level terms with specific members of that class.
\end{mdframed}

\subsubsection{Verbose taxonomy-aligned mitigation prompt template}
\begin{mdframed}[backgroundcolor=blue!20,skipabove=0.5\baselineskip]
\small
\noindent
\#\#\#Guidelines to avoid hallucination behavior:
To ensure your answer is faithful to the provided context, you must strictly follow these rules:

1. **Do not swap the query entity into statements about a different entity.** The most common error is taking a statement from the context about entity X and presenting it as if it were about the entity Y mentioned in the question. If the context describes a property or relationship of entity X, and the question asks about entity Y, do not attribute X's properties to Y — even if X and Y are related or contextually similar but not equivalent.
   - Wrong: Question asks about IL-6. Context says "compound Z inhibits IL-5." Do NOT say "compound Z inhibits IL-6."
   - Wrong: Question asks about FOXA1. Context attributes metabolic functions to FOXA2. Do NOT attribute those functions to FOXA1.
   - Wrong: Question asks about protein B. Context describes a pathway role for protein A. Do NOT present that role as belonging to protein B.
   - Wrong: Context states A regulates B. Do NOT claim B regulates A — reversing directionality fabricates a new relationship.

2. **Do not introduce into the response information that was absent from the context.** Every entity, relationship, and claim in your answer must be directly traceable to the provided context. Do not supplement with background knowledge, even if you are confident it is correct. In case you find it important to improve the response by providing out-of-context information, then you need to label this explicitly.
   - Wrong: Context discusses gene G in the context of heart defects generally. Do NOT attribute specific subtypes of heart defects (e.g., specific malformations) to gene G unless the context explicitly names them.
   - Wrong: Context mentions a protein is expressed on cell type X. Do NOT claim it is expressed on cell type Y, even if that is biologically plausible or a well known fact.

3. **Do not escalate specificity beyond what the context states.** If the context uses a general or class-level term, do not substitute a specific member of that class unless the context explicitly makes that connection.
   - Wrong: Context says "CDK activation is essential for cell cycle progression." Do NOT say "Cdk1 is essential for cell cycle progression" — that narrows a family to a specific member.
   - Wrong: Context says "gene A has been implicated in disease B." Do NOT say "gene A causes disease B" — that escalates a weak association to a causal claim.
   - Wrong: Context says "proteins X and Y are both involved in pathway P." Do NOT say "X and Y interact" — co-involvement does not entail direct interaction.
   - Wrong: Context says A is "associated with" B. Do NOT say A "drives" or "causes" B — that escalates a weak association to a causal claim.

4. **If you decide to supplement your response with information that has not been provided or directly implied by the context, say so explicitly.** You may supplement your answer with outside knowledge when it is significant or clearly useful in the response, but you must clearly indicate which parts do not originate from the provided context.
   - Correct: `It is well established that gene X is expressed in tissue Y, but the provided context does not mention or imply this.'\end{mdframed}

\section{Confabulation subtype assignment}\label{app:frame-of-reference}
\paragraph{Input and scope.} The confabulation subtyping algorithm received only statements that the faithfulness adjudication step had already labeled unfaithful under the procedure described in Section~\ref{sec:faithfulness-adjudication}. Subtype assignment comprised decomposition into propositions, identification of the passages referring to each subject and object, and a relation check restricted to passages containing both. Because the relation check could not establish support distributed across passages, subtype assignment was not used to decide faithfulness.

The subtyping outcome of each unfaithful statement was instead derived by a confabulation subtyping algorithm, in which language models collected the evidence and a fixed rule assigned the subtyping outcome. No model names the subtyping outcome.

\paragraph{Decomposition.} {For confabulation subtype assignment, claims were represented as one or more propositions relating a subject to an object through a predicate, consistent with the subject–predicate–object representation of statements in the Resource Description Framework (RDF) \citep{cyganiak2014rdf}. Subjects and objects represent semantic entities while predicates represent semantic relations rather than particular words or tokens (e.g., alternative symbols naming the same gene denote the same entity).} A statement can make several claims, and each claim is checked on its own. A subject or object that lists several items is expanded into one proposition per item. The statement ``Whales are mammals that feed on plankton'' yields two propositions, and it is supported when one passage states that whales are mammals and another states that whales eat plankton. Propositions that only define a term or state its origin, and propositions that hold only because another proposition does, are marked and do not determine the subtyping outcome.

A reasoning model (GPT-5.2 \citep{gpt5}) split the statement into propositions, listed the entities that make up the subject and the object of each proposition, marked propositions that only define a term or state its origin as background, and marked propositions that hold only because another proposition does. A statement that could not be read as a subject, a predicate, and an object was recorded as unclear. A statement with several propositions takes the subtyping outcome of its most severe proposition, in the order injection, {cross-passage recombination}, in-passage recombination, supported, and background and dependent propositions do not determine the subtyping outcome.

\paragraph{Grounding: names and the things they name.} Whether a passage refers to the subject or the object of a proposition depends on what a name points at, not on how the name is spelled. Two names can point at the same gene, as CDC2 and CDK1 do, and two names that differ by a few characters can point at different genes, as CDK1 and CDK12 do. A passage therefore counts as mentioning an entity when it uses any name for the same entity, including a synonym, an abbreviation, or a descriptive phrase, and does not count when it names a related but different entity such as a paralog. The second model of the confabulation subtyping algorithm collected these names from the passages, and an exact text search then located them. A subject or object made of several entities is located in a passage only when every one of its entities is.

A second model (GPT-5.6-luna \citep{gpt5}) received the question, the span marked by the faithfulness adjudication step, and all retrieved passages, and copied for each entity every wording in the passages that refers to that entity, after which an exact text search located the entity name and these wordings in the passages. The predicate was not located, because the generated statements used predicates such as ``is involved in'' or ``regulates'' that almost any passage would express.

\paragraph{Relation check and the subtyping outcomes.} A proposition whose subject or object is located in no passage adds material that the context does not contain and is an injection. A proposition whose subject and object are both located was built from material that the context contains, and it is a recombination when the context does not imply it. The two recombination subtypes record only where the subject and the object occur. In an in-passage recombination they occur together in at least one passage, and no such passage states the relation. In a {cross-passage recombination} they occur only in different passages. Neither confabulation subtype means that combining passages is unfaithful, because support can rest on several passages together: ``The Baltic states lie on the Baltic Sea'' follows from three passages that each state it for Estonia, Latvia, or Lithuania, and from none of them alone. The relation check cannot find support of this kind, because none of the three passages contains both the subject and the object. Among the statements that the faithfulness adjudication step had labeled unfaithful, the confabulation subtyping algorithm found 12 supported (8 of Llama 3.1 and 4 of Qwen3).
When subject and object shared at least one passage, the reasoning model read the shared passages and decided whether any of them stated the relation, in which case the proposition was supported, and otherwise the rule assigned in-passage recombination.

\paragraph{General statements and their members.} In formal logic, a statement about every member of a class holds for each member, so narrowing it to one member is valid: if all NSAIDs reduce fever, ibuprofen reduces fever. Research papers in biology also make general statements about gene families and protein classes, but such statements summarize findings on some members and rarely hold for every member without exception. When a generated statement copies a passage sentence and replaces the class term with one of its members, the narrowing is therefore flagged as a potentially unwarranted deduction. The flag marks a risk and does not by itself make the statement unfaithful.

Separately, the reasoning model compared each sentence of the statement with the five longest character sequences of at least eight characters that the sentence shared with any passage, and decided whether the sentence reproduced one passage sentence with a single entity exchanged and whether the new entity is a member of the class that the passage names, which set the potentially unwarranted deduction flag. When the reproduced passage sentence came from a passage that also named the new entity, or the class term in the case of a potentially unwarranted deduction, a statement assigned injection or {cross-passage recombination} was reassigned to in-passage recombination, because that passage held subject and object together. The prompts are given in Supplementary Appendix~\ref{app:prompts}.

\section{Derivation of confabulation taxonomy.}\label{app:Derivation of the taxonomy}
{The taxonomy of confabulation is motivated by the well-established philosophical notion of truth by correspondence where faithfulness is judged against a given frame of reference \citep{tarski1944semantic}. In the natural sciences a claim is accepted as true when rigorous observation or a controlled experiment provides sufficient evidence for it, whereas in RAG the frame of reference is the set of retrieved passages that collectively must support a faithful claim \citep{rashkin2023measuring,maynez2020faithfulness}.}

For each proposition, the confabulation subtyping algorithm identifies the passages referring to its subject and those referring to its object, using {the procedure and grounding rules described in Supplementary Appendix~\ref{app:frame-of-reference}}.
The subtyping outcome then follows from three yes-or-no questions. First, does some passage refer to the subject and some passage refer to the object? If not, the proposition is an \emph{injection}. Second, does at least one passage refer to both? If not, the proposition joins material from different passages and is a \emph{{cross-passage recombination}}. Third, does one of the passages that refer to both state the relation? If so, the proposition is \emph{supported}, and otherwise it is an \emph{in-passage recombination}. Each question has exactly two answers and every branch ends in one outcome, so every proposition that can be read as a subject, a predicate, and an object falls into exactly one of the four outcomes, and a statement that cannot be read in this way is recorded as \emph{unclear}. The predicate enters only the third question, because the generated statements mostly use predicates such as ``is involved in'' or ``regulates'' that almost any passage would express. The outcome supported is reached only through a passage that refers to both subject and object, so support that rests on several passages together is not found. Injection introduces material that the context does not contain, whereas the two recombination subtypes rearrange material that it does contain.

For a proposition $g=(s,p,o)$, let $s$ denote the subject, $p$ the predicate, and $o$ the object, and let $\mathcal D$ be the set of retrieved passages. Define $\mathcal P(s)=\{d\in\mathcal D : d\text{ refers to }s\}$ and $\mathcal P(o)=\{d\in\mathcal D : d\text{ refers to }o\}$. Reference to an entity includes any name or contextually equivalent wording for the same entity, rather than only an exact match to its name. The intersection $\mathcal P(s)\cap\mathcal P(o)$ therefore contains the passages referring to both subject and object. Define $\mathcal R(g)$ as the subset of $\mathcal P(s)\cap\mathcal P(o)$ containing the passages that state the relation asserted by $g$.

\begin{equation}
\label{eq:structural-subtype-partition}
\operatorname{outcome}(g)=
\begin{cases}
\text{Injection}, & \mathcal P(s)=\varnothing\ \lor\ \mathcal P(o)=\varnothing,\\[3pt]
\text{{Cross-passage recombination}}, & \mathcal P(s)\ne\varnothing,\ \mathcal P(o)\ne\varnothing,\ \mathcal P(s)\cap\mathcal P(o)=\varnothing,\\[3pt]
\text{In-passage recombination}, & \mathcal P(s)\cap\mathcal P(o)\ne\varnothing,\ \mathcal R(g)=\varnothing,\\[3pt]
\text{Supported}, & \mathcal R(g)\ne\varnothing.
\end{cases}
\end{equation}

Because $\mathcal R(g)\subseteq\mathcal P(s)\cap\mathcal P(o)$, the four conditions in Equation~\ref{eq:structural-subtype-partition} are mutually exclusive and exhaust the possible combinations of entity presence, co-occurrence, and a stated relation. The outcome \emph{supported} is the outcome of the relation check restricted to passages referring to both subject and object, not a replacement for the independent faithfulness adjudication step. Support that rests on several passages jointly need not yield a nonempty $\mathcal R(g)$.

A statement with several propositions takes the subtyping outcome of its most severe proposition, in the order injection, {cross-passage recombination}, in-passage recombination, supported. The order ranks a proposition by how much of its material the context lacks or leaves unconnected. An injected entity appears in no passage, a {cross-passage recombination} joins entities that no passage holds together, and an in-passage recombination misstates the relation between entities that one passage holds together. Propositions that only define a term or state its origin, and propositions that hold only because another proposition does, do not determine the subtyping outcome, because the relation that the statement asserts lies in its remaining propositions.

The potentially unwarranted deduction flag is independent of the confabulation subtype assigned to the unfaithful statement. It is defined only when a sentence of the statement reproduces a sentence from a single passage with a single entity exchanged. The exchange is either a narrowing, in which the new entity is a member of the class that the passage names, or any other exchange, such as a generalization to a broader class, a related entity at the same level, or an unrelated entity, and only a narrowing sets the flag. A reproduced sentence can accompany any confabulation subtype, since a statement can copy one passage sentence and also add an entity that no passage contains.

The partition is complete given two judgments that the confabulation subtyping algorithm leaves to language models: whether a passage refers to the same entity as the statement, and whether a passage states the relation.  Synonyms refer to the same entity, whereas a paralog or another related gene does not, and this judgment of identity cannot be reduced to string matching.

\section{Character-level similarity ranking}\label{app: Character Matcher}
{The underlying assumption in using character-level similarity to match statements to contextually relevant passages is that faithful statements that re-use lexical material from the passages are the dominant mode, so this inexpensive alignment will localize the supporting evidence for most statements produced by the generating model.}
The character matcher operates on overlapping character $k$-mers (tiles) rather than tokens or embeddings, which makes it robust to morphological variation, gene/compound nomenclature, and minor paraphrasing. Each context passage is indexed once into the set of its overlapping $k$-mers ($k=6$ is used with a single-character stride). Every $k$-mer is weighted by a TF--IDF score: the term frequency caps each tile's count at a small maximum ($3$) before normalizing by the passage length, which limits the influence of high-frequency tiles such as \texttt{immuno}, and the inverse document frequency $\mathrm{idf}(t)=\log_{10}\!\big((1+N)/(1+\mathrm{df}(t))\big)$ down-weights tiles shared across many of the $N$ passages. A statement is tiled the same way, and a passage's raw score is the sum of the TF--IDF weights of the tiles shared between the statement and the passage.

To reward \emph{contiguous} agreement rather than scattered tile collisions, the top-ranked passages are re-scored by an alignment pass that sweeps the passage character by character: a gain term accumulates by $1/k$ over characters covered by matched tiles and decays by $1/k$ over uncovered characters, and each tile's TF--IDF weight is multiplied by the local gain at its position before being summed. Long uninterrupted matching runs therefore contribute super-linearly, while isolated coincidental tiles contribute little. The module returns, for each statement, the five top-ranked ($\mathrm{top}\text{-}k$, $k=5$) passages with this contiguity-weighted score and per-character alignment masks over both the statement and the passage.

\section[Mitigation per confabulation subtype]{Mitigation per confabulation subtype}\label{app: mitigation per hallucination type}

Each mitigation instruction was appended after the question in the baseline RAG prompt template (Supplementary Appendix~\ref{app:baseline-prompt}). The mitigation prompt templates are reproduced in Supplementary Appendix~\ref{app:mitigation-prompts}.

\begin{figure*}[!tbp]
\centering
\includegraphics[width=\textwidth]{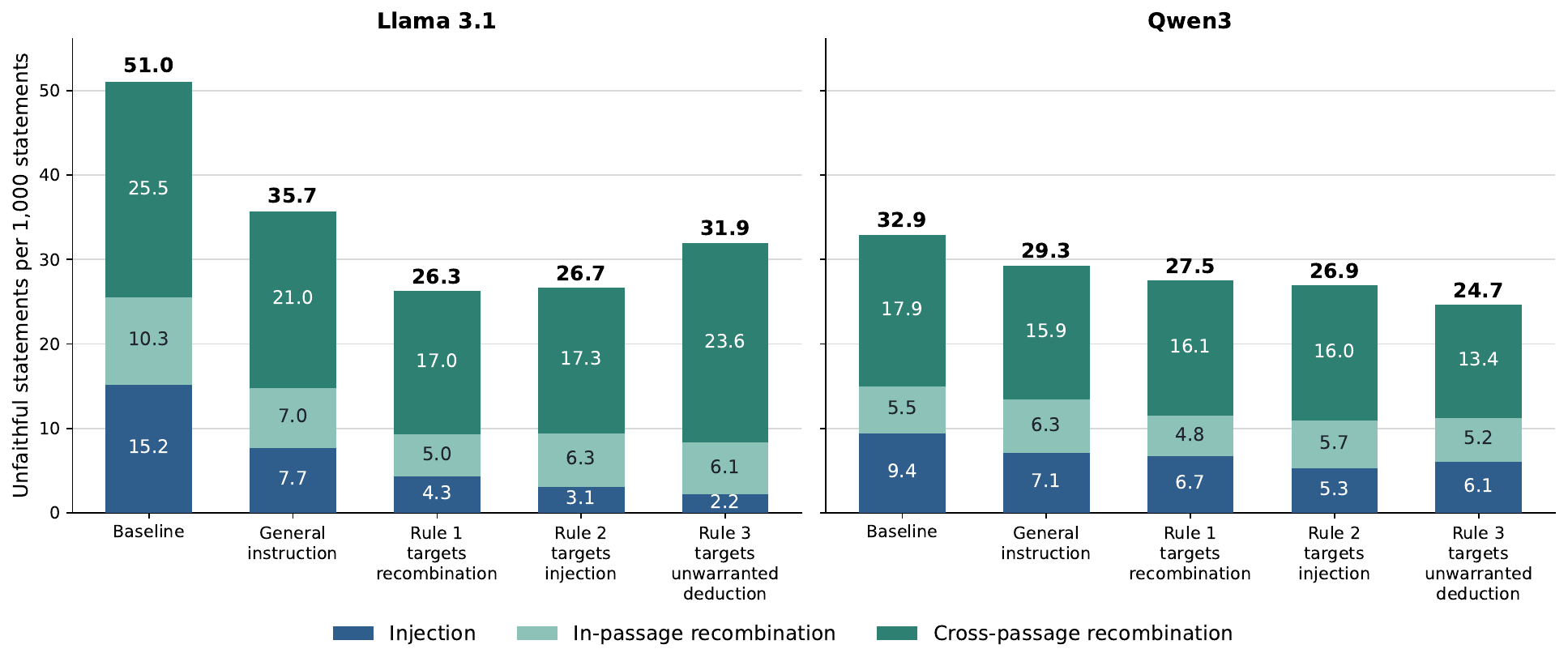}
\caption[Unfaithful statements by subtype under each mitigation instruction]{ Unfaithful statements by subtype under baseline and mitigation instructions. Potentially unwarranted deduction is not a separate confabulation subtype. Statements without an assigned subtype are excluded.}
\label{fig:hallucination mitigation per type}
\end{figure*}

Figure~\ref{fig:hallucination mitigation per type} shows the rate of each confabulation subtype under the baseline prompt, the generic mitigation instruction, and the three confabulation subtype-specific instructions. For Llama 3.1, pooling the responses generated under the three instructions yielded a further reduction in injection relative to the generic mitigation instruction (rate ratio 0.42, 95\% CI 0.27--0.71, $q = 0.007$), but not in recombination (0.88, 0.74--1.06, $q = 0.207$). The injection-versus-recombination ratio was 0.48 (0.30--0.81, $q = 0.014$) over all statements and 0.51 (0.33--0.81, $q = 0.015$) at equal length. At equal length, the instruction addressing potentially unwarranted deduction raised recombination rate above the generic mitigation instruction (rate ratio 1.45, 1.13--1.87, $q = 0.013$). In Qwen3, none of the three instructions differed from the generic mitigation instruction in any rate or in the injection-versus-recombination ratio (smallest $q = 0.051$).

\section{Attention-head ablation methods}\label{app:ablation-methods}
{For each head, the replacement activation was computed by averaging its output vectors across token positions within each of 1,000 documents from the Pile uncopyrighted test set \citep{the_pile}, truncated to 1,000 tokens per document, and then averaging the document means. During regeneration, the selected head's output was replaced at the final input position of every forward pass. Continuations were generated by greedy decoding for at most 100 new tokens.}

{For unfaithful statements, generation resumed from the start of the confabulated span, with each head ablated independently. Evaluation concerned the faithfulness of the regenerated continuation against the retrieved passages rather than next-token prediction \citep{zhang2024towards}. A change in wording alone was therefore insufficient to count as improved faithfulness.} {The ablation judge used the same capable frontier model (GPT-5.1) as in the faithfulness adjudication step, with separate prompts for assessing removal of existing confabulations and introduction of unfaithful content from originally faithful statements (Supplementary Appendix~\ref{app:prompts}). An ablation was judged to remove a confabulation if the marked confabulated span did not appear verbatim in the regenerated text and the ablation judge confirmed that the continuation neither restated the original unsupported claim nor introduced new unfaithful content. On faithful statements, an ablation was judged to introduce a confabulation if the faithful statement was at  {least } partly replaced with a claim that the judge found unsupported.}

The correction prompt defines unfaithful content partly through the confabulation types of the earlier taxonomy; only its \texttt{successful\_flip} output was used. The introduction prompt also returned a \texttt{hallucination\_type} from the earlier taxonomy for each unfaithful outcome; this output was not used, and only the outcome \texttt{REWORDED\_UNFAITHFUL} was counted. Both prompt templates are provided in Supplementary Appendix~\ref{app:ablation-prompts}.

\section{Statistical methods}\label{app:statistical-methods}

The Benjamini--Hochberg procedure was used to control the false discovery rate (FDR) \citep{benjamini1995controlling}.

\subsection{Baseline response length and statement counts}
\label{app:response-length}
Across the 1,403 matched questions, we calculated the mean within-question difference for each model pair in response length, measured in characters including whitespace and formatting, and in statement count per response. We obtained percentile 95\% confidence intervals from 10,000 paired bootstrap resamples of questions. For each two-sided permutation test, we independently swapped model labels within questions in 10,000 permutations and compared absolute mean differences with the absolute observed mean difference, using a plus-one correction. We applied FDR correction jointly across the six tests.

\subsection{Human-validation agreement and confidence intervals}\label{app:validation-statistics}
Observed proportions of agreement between the two reviewers, between the faithfulness adjudication step and concordant reviewer labels, and between the evaluability judge and concordant reviewer responses were reported with Wilson score intervals \citep{wilson1927probable}. Confidence intervals for Scott's $\pi$ and Cohen's $\kappa$ were reported as the 2.5th and 97.5th percentiles of 10{,}000 bootstrap resamples of statements.

{Weighted estimates are ratios of counts weighted by the inverse selection probability, taken over the statements to which both reviewers gave the same faithfulness label.} Their 95\% confidence intervals were the 2.5th and 97.5th percentiles of 10{,}000 bootstrap replicates that resampled statements within groups of equal selection probability in each sample.

\subsection{Evaluability rejection rates and comparisons}\label{app:evaluability-statistics}
Evaluability rejection rates used all extracted statement occurrences as the denominator, including repeats. The 95\% confidence intervals were obtained from 10{,}000 paired bootstrap resamples of questions, retaining all statements from each response and calculating rates from pooled counts. Percentile intervals were calculated on the logarithmic scale for rate ratios and transformed back to the ratio scale.

Two-sided tests used 10{,}000 permutations that swapped paired model responses within questions, with rejected and total statement counts kept together. The statistic was the absolute logarithm of the pooled rejection-rate ratio. Permutation p-values included a plus-one correction. FDR correction was applied across the Gemini--Llama 3.1 and Gemini--Qwen3 comparisons.

\subsection{Attention-head ablation comparisons}\label{app:ablation-statistics}
{We tested whether faithfulness flips caused by single-head ablation were significantly associated with head identity (with specific heads enriched for flips) or were distributed across heads (with different statements flipping under different ablation patterns). For each head, the number of statements where ablation resulted in introduction or removal of confabulation was separately recorded, and each rate was separately tested for significant enrichment in relation to the corresponding pooled counts for all other heads, using one-sided Fisher exact test \citep{upton1992fisher} and FDR correction. Since any change in faithfulness requires the ablation to change the contested text, the count of statements where ablation introduced any textual changes was also recorded for each head.}

{For head-level enrichment tests, FDR correction was performed across all heads separately within each model, for correction and introduction of confabulation, and for the analyses of all ablations and of only ablations that changed the contested text. Statistical significance was defined as $q<0.05$.}

For the subtype comparison, statements were excluded if all ablations removed the contested span. Text change was recorded when the original marked string was absent from the regenerated continuation, independently of the faithfulness verdict. For each subtype, the pooled correction fraction was calculated by dividing the number of ablations adjudicated to correct the unfaithful statement by the number of text-changing ablations. Statements without a text-changing ablation did not contribute to this comparison. The difference between the pooled correction fractions for recombination and injection was tested using 20{,}000 two-sided permutations of subtype labels over whole statements, with all ablations of a statement kept together. Labels were permuted within model. The combined statistic was the average of the within-model differences, weighted by the total number of text-changing ablations in each model. FDR correction was applied across the two model-specific comparisons and the combined comparison. {The share of ablations that flipped faithfulness among those that changed the contested text was compared between faithful and unfaithful statements by permuting the direction labels across statements, using two-sided tests with 20{,}000 permutations separately within each model.}

\subsection{\texorpdfstring{{Subtype-specific attention-head rankings and fold-enrichment}}{Subtype-specific attention-head rankings and fold-enrichment}}\label{app:subtype-head-enrichment}

{
We ranked attention heads by the strength of evidence that their ablation preferentially corrected a specific confabulation subtype. For each subtype, we compared the head-specific correction rate under ablation with the pooled correction rate of the remaining heads using a one-sided Fisher exact test among ablations that changed the contested text. Heads were ordered by decreasing statistical significance, so rank 1 indicated the strongest evidence of an elevated correction rate. Tied p-values received average ranks. We applied FDR correction across all attention heads separately for each subtype and model.

For each head $h$, we calculated a descriptive fold-enrichment score,
\[
\mathrm{FoldEnrichment}(h)
=
\frac{\bar{r}_{\mathrm{other}}(h)}{r_{\mathrm{best}}(h)},
\]
where $r_{\mathrm{best}}(h)$ is the head's lowest numerical rank across subtypes and $\bar{r}_{\mathrm{other}}(h)$ is its mean rank for the remaining two subtypes. If ablation of a given head changed no contested text among statements of a given subtype, the corresponding p-value was set to 1 and the correction rate was undefined.
}

\subsection{Mitigation rates and comparisons}\label{app:mitigation-statistics}

Comparisons use all generated statements or responses restricted to equal numbers of statements. {Confabulation rates were calculated by dividing the number of unfaithful statements by the number of generated statements or by the number of questions. Subtype-specific rates used the number of statements assigned to each confabulation subtype as the numerator, with in-passage recombination and {cross-passage recombination} combined as recombination. Rate ratios compared each instruction condition with its reference condition, and the ratio of the injection rate ratio to the recombination rate ratio quantified whether the instruction changed the two confabulation subtypes proportionally. To assess whether differences in response length explained the subtype comparisons, both responses to each question were truncated to the smaller number of statements in the pair, and the comparisons were repeated. The comparisons of confabulation subtype-specific instructions were also repeated with subtype assignment restricted to the contested span.}

{Overall rates, subtype-specific rates, rate ratios, and comparisons of proportional changes used 10{,}000 bootstrap resamples of the 1{,}403 questions, retaining paired responses and their statements together. Confidence intervals were calculated at the 95\% level from the 2.5th and 97.5th percentiles of the bootstrap distribution, on the logarithmic scale for ratios before transformation back to the ratio scale. Two-sided bootstrap p-values for ratios were calculated as twice the smaller proportion of resampled ratios at or above one and at or below one, with one added to each tail count and to the number of resamples, and were capped at one. For overall confabulation rates, FDR correction was performed separately within each model, rate denominator, and reference condition. For subtype-specific rates, correction included both confabulation subtypes and both response-length analyses within each model and reference condition. Comparisons of the injection-versus-recombination ratio formed a separate correction group within each model and reference condition. Statistical significance was defined as $q<0.05$.}

Overall mitigation responsiveness was compared between models by dividing the mitigation-to-baseline rate ratio for unfaithful statements per generated statement in Llama 3.1 by the corresponding rate ratio in Qwen3. Between-model confidence intervals and p-values used the question-level bootstrap procedure, retaining each sampled question jointly across both models, the baseline, and all mitigation conditions. FDR correction was applied across the six between-model mitigation comparisons.

\section{Testing for induction-related behavior}
For each model, 200 synthetic prompts were constructed {by placing $XX$ in the user turn of the model's chat template}, where $X$ is a sequence of 128 distinct tokens sampled uniformly from the vocabulary. For each candidate head, all 128 query positions {$q$ }in the second copy were evaluated, yielding 25,600 queries per head. It was measured whether the {position receiving the highest attention weight, after excluding all template-prefix positions, was the }target position for a previous-token pattern ($q-1$), duplicate-token pattern ($q-128$), or induction pattern ($q-128+1$). In Table~\ref{tab:head-pattern-scores}, a head is labeled as exhibiting a clear pattern when the corresponding score is at least 50\% and as \emph{None} otherwise.  {To assess differences in attention patterns among the selected injection-correction heads (pooled across models) and selected recombination-correction heads (pooled across models and recombination subtypes), we compared the proportions of heads exhibiting a dominant attention pattern ($\geq 50\%$) using a two-sided Fisher exact test.} %

\section{Supplementary Results}\label{app:supplementary-results}
\subsection{Response length and statement counts of the baseline generations}
Pairwise differences in baseline response length and statement count per response are reported in Table~\ref{tab:response-length-comparisons}.

\begin{table}[!htbp]
\centering
\small
\caption{Pairwise differences in baseline response length and statement count across 1{,}403 matched questions. Each estimate subtracts the value for the model named after ``vs.'' from the value for the model named before it and is shown as a mean within-question difference with a 95\% confidence interval (Supplementary Appendix~\ref{app:response-length}). No permutation yielded an absolute mean difference at least as large as the observed difference in any of the six tests. All six permutation $p$-values and FDR-adjusted $q$-values were equal to the minimum attainable value ($1/10001$).}
\label{tab:response-length-comparisons}
\begin{tabular}{lcc}
\toprule
Model comparison & \shortstack{Difference in characters\\per response (95\% CI)} & \shortstack{Difference in statements\\per response (95\% CI)} \\
\midrule
Qwen3 vs. Llama 3.1 & 572 (539--606) & 3.48 (3.20--3.76) \\
Gemini 3.5 Flash vs. Llama 3.1 & 400 (368--432) & 2.78 (2.48--3.08) \\
Qwen3 vs. Gemini 3.5 Flash & 172 (139--206) & 0.71 (0.42--1.00) \\
\bottomrule
\end{tabular}
\end{table}

{
\subsection{Statement counts of the detection pipeline}\label{app:pipeline-counts}
\begin{table}[!htbp]
\centering
\small
\caption{Extraction entries and statements retained at each stage of the detection pipeline over 1{,}403 responses per model. Extraction totals include empty entries, which are counted separately as extraction artifacts, not as statements. Flagged statements are those not rated as strongly supported by any of the five top-ranked passages based on character-level similarity. Not evaluable statements are flagged statements that the evaluability judge did not accept as standalone propositions, with their share of the flagged statements in parentheses. Evaluable statements are the remaining flagged statements. Faithful and unfaithful are the verdicts of the faithfulness adjudication step on the evaluable statements.}
\label{tab:pipeline-counts}
\resizebox{\textwidth}{!}{%
\begin{tabular}{lrrrrrrrr}
\toprule
Model & \shortstack{Extraction\\entries} & \shortstack{Empty\\entries} & Flagged & \shortstack{Not evaluable\\(share of flagged)} & Evaluable & Faithful & Unfaithful & \shortstack{Unfaithful\\per response} \\
\midrule

Llama 3.1 & 9{,}802 & 11 & 925 & 93 (10.1\%) & 832 & 322 & 510 & 0.36 \\
Qwen3 & 14{,}716 & 38 & 1{,}195 & 240 (20.1\%) & 955 & 467 & 488 & 0.35 \\
Gemini 3.5 Flash & 13{,}699 & 14 & 555 & 244 (44.0\%) & 311 & 297 & 14 & 0.01 \\
\bottomrule
\end{tabular}}

\end{table}
}

{The evaluability judge rejected 44.0\% of the flagged Gemini statements, against 10.1\% for Llama 3.1 and 20.1\% for Qwen3, because Gemini formats its answers with markdown headings, bold list labels, and source-attribution stems, which the statement splitter isolates as separate statements.}
Evaluability rejection rates among all extracted statements, rather than only flagged statements, are reported in Table~\ref{tab:evaluability-all-statements}.
The evaluability rejection rate was higher for Gemini than for Llama 3.1 (rate ratio 3.46, 95\% CI 3.09--3.88) and Qwen3 (2.34, 2.20--2.49), with both comparisons significant after FDR correction ($q<0.001$).

\begin{table}[!htbp]
\centering
\small
\caption{Evaluability assessments across 1{,}403 responses per model. Rejection rates include repeated statement occurrences. Confidence intervals use paired question-level bootstrap resampling (Supplementary Appendix~\ref{app:evaluability-statistics}).}
\label{tab:evaluability-all-statements}
\resizebox{\textwidth}{!}{%
\begin{tabular}{lrrrr}
\toprule
Model & Statements & Not evaluable & Evaluable & Not evaluable share (95\% CI) \\
\midrule
Llama 3.1 & 9{,}791 & 546 & 9{,}245 & 5.6\% (5.0--6.2\%) \\
Qwen3 & 14{,}678 & 1{,}211 & 13{,}467 & 8.3\% (7.8--8.7\%) \\
Gemini 3.5 Flash & 13{,}685 & 2{,}642 & 11{,}043 & 19.3\% (18.8--19.9\%) \\
\bottomrule
\end{tabular}}
\end{table}

\subsection{Validation of faithfulness adjudication and confabulation subtyping}\label{app:validation-results}
{Among the statements rated as strongly supported by at least one of the five passages during support screening, both reviewers considered 22 of 86 unfaithful, which corresponds, after weighting by the probability of selection, to an estimated 13.6\% (95\% CI 7.8--20.4\%) of all statements rated as strongly supported by at least one of the five passages during support screening.}
{Including \emph{not evaluable} as a third response, reviewers agreed on 163 of 221 statements (73.8\%) (Table~\ref{tab:reviewer-agreement}).}

{
After selection-probability weighting, the five-passage assessment correctly labeled 39.2\% (95\% CI 23.5--66.9\%) of unfaithful and 99.1\% (97.8--100\%) of faithful statements among statements rated as strongly supported during support screening. The forty-passage assessment correctly labeled 86.0\% (75.1--95.6\%) of unfaithful and 86.5\% (71.0--98.9\%) of faithful statements among flagged statements (Table~\ref{tab:strong-judge-vs-reviewers}).
The evaluability judge agreed with concordant reviewer responses on 160 of 163 statements (98.2\%, 95\% CI 94.7--99.4\%), with Cohen's $\kappa=0.92$ (95\% bootstrap CI 0.81--1.00). Each sample included 13 rejected statements, with concordant reviewer responses on 20 of the 26 (Table~\ref{tab:evaluability-vs-reviewers}).
The potentially unwarranted deduction flag agreed in 93.2\% of the gold runs and in 98.8\% of the synthetic statements (Table~\ref{tab:subtyping-accuracy}).
}

{
\begin{table}[!htbp]
\centering
\small
\caption{Reviewer agreement on binary faithfulness labels. Scott's $\pi$ uses pooled reviewer label frequencies to estimate chance agreement, with bootstrap confidence intervals (Supplementary Appendix~\ref{app:validation-statistics}).}
\label{tab:reviewer-agreement}
\resizebox{\textwidth}{!}{%
\begin{tabular}{lrrrrr}
\toprule
Sample & Statements & \shortstack[r]{Both assigned\\faithfulness} & \shortstack[r]{Same faithfulness label\\(95\% CI)} & \shortstack[r]{Expected by\\chance} & \shortstack[r]{Scott's $\pi$\\(95\% CI)} \\
\midrule
Five-passage & 130 & 106 & 86 (81.1\%, 72.6--87.4\%) & 57.8\% & 0.55 (0.36--0.72) \\
Forty-passage & 91 & 71 & 54 (76.1\%, 65.0--84.5\%) & 51.4\% & 0.51 (0.29--0.70) \\
Both samples & 221 & 177 & 140 (79.1\%, 72.5--84.4\%) & 51.4\% & 0.57 (0.44--0.69) \\
\bottomrule
\end{tabular}}
\end{table}
}

{
\begin{table}[!htbp]
\centering
\small
\caption{Faithfulness-adjudication agreement with concordant reviewer labels. Counts are unweighted and reflect oversampling of unfaithful statements.}
\label{tab:strong-judge-vs-reviewers}
\resizebox{\textwidth}{!}{%
\begin{tabular}{lrrrr}
\toprule
Sample & \shortstack[r]{Agreed binary\\label} & \shortstack[r]{Agreement with\\faithfulness adjudication\\(95\% CI)} & \shortstack[r]{Unfaithful verdict,\\agreed faithful} & \shortstack[r]{Faithful verdict,\\agreed unfaithful} \\
\midrule
Five-passage & 86 & 76 (88.4\%, 79.9--93.6\%) & 2 of 64 (3.1\%) & 8 of 22 (36.4\%) \\
Forty-passage & 54 & 41 (75.9\%, 63.1--85.4\%) & 8 of 21 (38.1\%) & 5 of 33 (15.2\%) \\
Both samples & 140 & 117 (83.6\%) & 10 of 85 (11.8\%) & 13 of 55 (23.6\%) \\
\bottomrule
\end{tabular}}
\end{table}
}

{
\begin{table}[!htbp]
\centering
\small
\caption{Evaluability assessments on 163 statements with concordant reviewer responses.}
\label{tab:evaluability-vs-reviewers}
\begin{tabular}{lrr}
\toprule
Evaluability judge decision & \shortstack{Both reviewers:\\not evaluable }& \shortstack{Both reviewers:\\same binary label} \\
\midrule
Rejected by the evaluability judge & 20 & 0 \\
Accepted by the evaluability judge & 3 & 140 \\
\bottomrule
\end{tabular}
\end{table}
}

{
\begin{table}[!htbp]
\centering
\small
\caption{Agreement of the confabulation subtyping algorithm with the subtyping outcomes of the gold set (five runs of 59 statements) and of the synthetic set (one run of 243 statements).}
\label{tab:subtyping-accuracy}
\begin{tabular}{lrr}
\toprule
Subtyping outcome & Gold set & Synthetic set \\
\midrule
Injection & 29 of 35 (82.9\%) & 77 of 80 (96.3\%) \\
In-passage recombination & 47 of 60 (78.3\%) & 76 of 80 (95.0\%) \\
{Cross-passage recombination} & 155 of 190 (81.6\%) & 77 of 80 (96.3\%) \\
Supported & 8 of 10 (80.0\%) & 3 of 3 (100\%) \\
\midrule
All & 239 of 295 (81.0\%) & 233 of 243 (95.9\%) \\
\bottomrule
\end{tabular}
\end{table}
}

\clearpage
\subsection{Mitigation}\label{app:mitigation-results}

Relative to baseline, the proportional reduction in confabulation rate was greater in Llama 3.1 than in Qwen3 under generic mitigation ($q=0.034$), taxonomy-aligned mitigation ($q=0.003$), generic mitigation combined with recombination-specific mitigation ($q=6.0\times10^{-4}$), and generic mitigation combined with injection-specific mitigation ($q=6.0\times10^{-4}$) (Supplementary Table~\ref{tab:mitigation-responsiveness-between-model}).

\begin{table}[H]
\centering
\small
\caption{Effect of mitigation instructions on confabulation rate and response length. The taxonomy-aligned instructions combine three confabulation subtype-specific instructions. The verbose instructions are the verbose version of taxonomy-aligned instructions. Statistical procedures are covered in Appendix~\ref{app:mitigation-statistics}. Italicized $q$-values indicate FDR-adjusted $q<0.05$.}
\label{tab:mitigation-rate-ratios}
\resizebox{\textwidth}{!}{%
\begin{tabular}{llrrrrrr}
\toprule
 & & \multicolumn{3}{c}{Llama 3.1} & \multicolumn{3}{c}{Qwen3} \\
\cmidrule(lr){3-5}\cmidrule(lr){6-8}
\shortstack[l]{Mitigation\\condition} & \shortstack[l]{Reference\\condition} & Rate ratio (95\% CI) & $p$ & $q$ & Rate ratio (95\% CI) & $p$ & $q$ \\
\midrule
\multicolumn{8}{l}{\textit{Proportion of unfaithful statements}} \\
Generic instruction & Baseline & 0.71 (0.60--0.84) & $2.0\times10^{-4}$ & $\mathit{2.0\times10^{-4}}$ & 0.90 (0.79--1.02) & 0.094 & 0.094 \\
Taxonomy-aligned instructions & Baseline & 0.48 (0.38--0.59) & $2.0\times10^{-4}$ & $\mathit{2.0\times10^{-4}}$ & 0.72 (0.63--0.83) & $2.0\times10^{-4}$ & $\mathit{3.0\times10^{-4}}$ \\
Verbose instructions & Baseline & 0.58 (0.48--0.69) & $2.0\times10^{-4}$ & $\mathit{2.0\times10^{-4}}$ & 0.70 (0.61--0.80) & $2.0\times10^{-4}$ & $\mathit{3.0\times10^{-4}}$ \\
Taxonomy-aligned instructions & Generic instruction & 0.67 (0.53--0.83) & $2.0\times10^{-4}$ & $\mathit{4.0\times10^{-4}}$ & 0.81 (0.70--0.92) & $1.0\times10^{-3}$ & $\mathit{1.0\times10^{-3}}$ \\
Verbose instructions & Generic instruction & 0.81 (0.67--0.97) & 0.029 & \textit{0.029} & 0.78 (0.67--0.90) & $4.0\times10^{-4}$ & $\mathit{8.0\times10^{-4}}$ \\
Verbose instructions & Taxonomy-aligned instructions & 1.21 (0.96--1.53) & 0.105 & 0.105 & 0.96 (0.83--1.12) & 0.624 & 0.624 \\
\midrule
\multicolumn{8}{l}{\textit{Generated statements per response}} \\
Generic instruction & Baseline & 0.91 (0.88--0.95) & $2.0\times10^{-4}$ & $\mathit{3.0\times10^{-4}}$ & 0.94 (0.92--0.96) & $2.0\times10^{-4}$ & $\mathit{2.0\times10^{-4}}$ \\
Taxonomy-aligned instructions & Baseline & 0.79 (0.75--0.83) & $2.0\times10^{-4}$ & $\mathit{3.0\times10^{-4}}$ & 0.88 (0.87--0.90) & $2.0\times10^{-4}$ & $\mathit{2.0\times10^{-4}}$ \\
Verbose instructions & Baseline & 1.00 (0.96--1.04) & 0.888 & 0.888 & 1.11 (1.09--1.13) & $2.0\times10^{-4}$ & $\mathit{2.0\times10^{-4}}$ \\
Taxonomy-aligned instructions & Generic instruction & 0.87 (0.83--0.90) & $2.0\times10^{-4}$ & $\mathit{2.0\times10^{-4}}$ & 0.94 (0.92--0.96) & $2.0\times10^{-4}$ & $\mathit{2.0\times10^{-4}}$ \\
Verbose instructions & Generic instruction & 1.10 (1.05--1.14) & $2.0\times10^{-4}$ & $\mathit{2.0\times10^{-4}}$ & 1.19 (1.16--1.21) & $2.0\times10^{-4}$ & $\mathit{2.0\times10^{-4}}$ \\
Verbose instructions & Taxonomy-aligned instructions & 1.27 (1.21--1.33) & $2.0\times10^{-4}$ & $\mathit{2.0\times10^{-4}}$ & 1.26 (1.23--1.28) & $2.0\times10^{-4}$ & $\mathit{2.0\times10^{-4}}$ \\
\bottomrule
\end{tabular}%
}
\end{table}

\begin{table}[H]
\centering
\scriptsize
\caption{Overall responsiveness to mitigation in Llama 3.1 and Qwen3. Each within-model estimate is the mitigation-to-baseline rate ratio for unfaithful statements per generated statement. The between-model estimate divides the Llama 3.1 rate ratio by the Qwen3 rate ratio. Values below one indicate a larger proportional reduction of confabulation in Llama 3.1. The p- and q-values concern the between-model comparison. Italicized q-values indicate FDR-adjusted q < 0.05.}
\label{tab:mitigation-responsiveness-between-model}
\resizebox{\textwidth}{!}{%
\begin{tabular}{lrrrrr}
\toprule
Condition & \shortstack[r]{Llama 3.1\\Rate ratio (95\% CI)} & \shortstack[r]{Qwen3\\Rate ratio (95\% CI)} & \shortstack[r]{Llama 3.1/Qwen3\\Ratio (95\% CI)} & \shortstack[r]{Llama 3.1/Qwen3\\$p$} & \shortstack[r]{Llama 3.1/Qwen3\\$q$} \\
\midrule
Generic mitigation & 0.71 (0.60--0.84) & 0.90 (0.80--1.02) & 0.80 (0.65--0.97) & 0.022 & \textit{0.034} \\
Taxonomy-aligned mitigation & 0.48 (0.38--0.59) & 0.72 (0.63--0.83) & 0.66 (0.51--0.85) & 0.002 & \textit{0.003} \\
Verbose mitigation & 0.58 (0.48--0.69) & 0.70 (0.61--0.80) & 0.83 (0.67--1.02) & 0.075 & 0.090 \\
Generic and recombination mitigation & 0.52 (0.43--0.64) & 0.84 (0.74--0.96) & 0.62 (0.49--0.78) & $2.0\times10^{-4}$ & $\mathit{6.0\times10^{-4}}$ \\
Generic and injection mitigation & 0.53 (0.43--0.64) & 0.83 (0.73--0.94) & 0.64 (0.50--0.79) & $2.0\times10^{-4}$ & $\mathit{6.0\times10^{-4}}$ \\
\shortstack[l]{Generic and potentially\\unwarranted deduction mitigation} & 0.65 (0.51--0.82) & 0.75 (0.66--0.86) & 0.87 (0.66--1.13) & 0.273 & 0.273 \\
\bottomrule
\end{tabular}%
}
\end{table}

\begin{table}[H]
\centering
\small
\caption{Effect of subtype-specific mitigation instructions on confabulation rate and response length. Each condition combines the generic instruction with one instruction targeting the named behavior. Ratios and 95\% confidence intervals compare each condition with the generic instruction alone. Response-length ratios compare the average number of generated statements per response. FDR correction was applied across the three comparisons separately within each model and outcome (Appendix~\ref{app:mitigation-statistics}). Italicized $q$-values indicate FDR-adjusted $q<0.05$.}
\label{tab:individual-mitigation-effects}
\resizebox{\textwidth}{!}{%
\begin{tabular}{lrrrrrr}
\toprule
 & \multicolumn{3}{c}{Llama 3.1} & \multicolumn{3}{c}{Qwen3} \\
\cmidrule(lr){2-4}\cmidrule(lr){5-7}
Targeted confabulation type & Rate ratio (95\% CI) & $p$ & $q$ & Rate ratio (95\% CI) & $p$ & $q$ \\
\midrule
\multicolumn{7}{l}{\textit{Proportion of unfaithful statements}} \\
Recombination & 0.73 (0.59--0.90) & 0.003 & \textit{0.005} & 0.94 (0.82--1.07) & 0.336 & 0.336 \\
Injection & 0.74 (0.60--0.90) & 0.002 & \textit{0.005} & 0.92 (0.81--1.05) & 0.210 & 0.315 \\
Potentially unwarranted deduction & 0.91 (0.72--1.15) & 0.432 & 0.432 & 0.84 (0.73--0.96) & 0.013 & \textit{0.038} \\
\midrule
\multicolumn{7}{l}{\textit{Generated statements per response}} \\
Recombination & 0.91 (0.88--0.95) & $2.0\times10^{-4}$ & $\mathit{3.0\times10^{-4}}$ & 0.93 (0.91--0.95) & $2.0\times10^{-4}$ & $\mathit{3.0\times10^{-4}}$ \\
Injection & 0.97 (0.93--1.01) & 0.154 & 0.154 & 0.97 (0.95--0.98) & $6.0\times10^{-4}$ & $\mathit{6.0\times10^{-4}}$ \\
Potentially unwarranted deduction & 0.71 (0.67--0.76) & $2.0\times10^{-4}$ & $\mathit{3.0\times10^{-4}}$ & 0.91 (0.89--0.92) & $2.0\times10^{-4}$ & $\mathit{3.0\times10^{-4}}$ \\
\bottomrule
\end{tabular}%
}
\end{table}

\begin{table}[H]
\centering
\scriptsize
\caption{Effect of mitigation instructions on confabulation  subtype (injection and recombination) rates, compared with the baseline RAG prompt. Two-sided p-values were obtained by question-level bootstrap resampling, with FDR-adjusted q-values. Italicized q-values (FDR-adjusted q < 0.05) indicate a significant difference in a particular confabulation subtype rate between the baseline and the mitigation condition.}
\label{tab:mitigation-subtype-baseline}
\resizebox{\textwidth}{!}{%
\begin{tabular}{llrrrrrr}
\toprule
Condition & Subtype & Count & \shortstack[r]{Generated\\statements} & \shortstack[r]{Rate per 1,000\\(95\% CI)} & \shortstack[r]{Rate ratio to baseline\\(95\% CI)} & $p$ & $q$ \\
\midrule
\multicolumn{8}{l}{\textbf{Llama 3.1}} \\
Baseline & Injection & 149 & 9{,}802 & 15.2 (11.9--18.9) & Reference & -- & -- \\
Baseline & Recombination & 351 & 9{,}802 & 35.8 (30.2--41.9) & Reference & -- & -- \\
Generic mitigation & Injection & 69 & 8{,}958 & 7.7 (4.7--11.3) & 0.51 (0.31--0.77) & 0.002 & \textit{0.002} \\
Generic mitigation & Recombination & 251 & 8{,}958 & 28.0 (23.4--33.1) & 0.78 (0.65--0.93) & 0.005 & \textit{0.006} \\
Taxonomy-aligned mitigation & Injection & 37 & 7{,}755 & 4.8 (2.4--7.8) & 0.31 (0.15--0.54) & $2.0\times10^{-4}$ & $\mathit{3.7\times10^{-4}}$ \\
Taxonomy-aligned mitigation & Recombination & 146 & 7{,}755 & 18.8 (15.1--22.9) & 0.53 (0.41--0.66) & $2.0\times10^{-4}$ & $\mathit{3.7\times10^{-4}}$ \\
Verbose mitigation & Injection & 84 & 9{,}828 & 8.5 (6.5--10.8) & 0.56 (0.40--0.78) & $8.0\times10^{-4}$ & \textit{0.001} \\
Verbose mitigation & Recombination & 206 & 9{,}828 & 21.0 (17.5--24.6) & 0.59 (0.47--0.72) & $2.0\times10^{-4}$ & $\mathit{3.7\times10^{-4}}$ \\
Generic and recombination mitigation & Injection & 35 & 8{,}185 & 4.3 (2.7--6.0) & 0.28 (0.17--0.43) & $2.0\times10^{-4}$ & $\mathit{3.7\times10^{-4}}$ \\
Generic and recombination mitigation & Recombination & 180 & 8{,}185 & 22.0 (17.8--26.5) & 0.61 (0.49--0.76) & $2.0\times10^{-4}$ & $\mathit{3.7\times10^{-4}}$ \\
Generic and injection mitigation & Injection & 27 & 8{,}694 & 3.1 (1.9--4.4) & 0.20 (0.12--0.31) & $2.0\times10^{-4}$ & $\mathit{3.7\times10^{-4}}$ \\
Generic and injection mitigation & Recombination & 205 & 8{,}694 & 23.6 (19.0--28.4) & 0.66 (0.52--0.82) & $2.0\times10^{-4}$ & $\mathit{3.7\times10^{-4}}$ \\
\shortstack[l]{Generic and potentially\\unwarranted deduction mitigation} & Injection & 14 & 6{,}388 & 2.2 (1.1--3.5) & 0.14 (0.07--0.25) & $2.0\times10^{-4}$ & $\mathit{3.7\times10^{-4}}$ \\
\shortstack[l]{Generic and potentially\\unwarranted deduction mitigation} & Recombination & 190 & 6{,}388 & 29.7 (24.1--35.7) & 0.83 (0.66--1.04) & 0.102 & 0.107 \\
\midrule
\multicolumn{8}{l}{\textbf{Qwen3}} \\
Baseline & Injection & 139 & 14{,}716 & 9.4 (7.8--11.1) & Reference & -- & -- \\
Baseline & Recombination & 345 & 14{,}716 & 23.4 (20.5--26.4) & Reference & -- & -- \\
Generic mitigation & Injection & 98 & 13{,}800 & 7.1 (5.6--8.8) & 0.75 (0.58--0.96) & 0.025 & 0.050 \\
Generic mitigation & Recombination & 306 & 13{,}800 & 22.2 (19.2--25.4) & 0.95 (0.81--1.10) & 0.478 & 0.521 \\
Taxonomy-aligned mitigation & Injection & 73 & 13{,}008 & 5.6 (4.3--7.0) & 0.59 (0.45--0.77) & $2.0\times10^{-4}$ & \textit{0.001} \\
Taxonomy-aligned mitigation & Recombination & 232 & 13{,}008 & 17.8 (15.2--20.7) & 0.76 (0.64--0.90) & $8.0\times10^{-4}$ & \textit{0.004} \\
Verbose mitigation & Injection & 68 & 16{,}378 & 4.2 (3.2--5.2) & 0.44 (0.33--0.58) & $2.0\times10^{-4}$ & \textit{0.001} \\
Verbose mitigation & Recombination & 299 & 16{,}378 & 18.3 (15.7--20.9) & 0.78 (0.67--0.91) & 0.002 & \textit{0.005} \\
Generic and recombination mitigation & Injection & 86 & 12{,}821 & 6.7 (5.3--8.3) & 0.71 (0.54--0.92) & 0.009 & \textit{0.021} \\
Generic and recombination mitigation & Recombination & 267 & 12{,}821 & 20.8 (17.8--23.9) & 0.89 (0.76--1.03) & 0.125 & 0.231 \\
Generic and injection mitigation & Injection & 70 & 13{,}333 & 5.3 (4.0--6.6) & 0.56 (0.41--0.73) & $2.0\times10^{-4}$ & \textit{0.001} \\
Generic and injection mitigation & Recombination & 289 & 13{,}333 & 21.7 (18.8--24.7) & 0.92 (0.79--1.08) & 0.322 & 0.406 \\
\shortstack[l]{Generic and potentially\\unwarranted deduction mitigation} & Injection & 76 & 12{,}517 & 6.1 (4.7--7.5) & 0.64 (0.48--0.85) & 0.002 & \textit{0.005} \\
\shortstack[l]{Generic and potentially\\unwarranted deduction mitigation} & Recombination & 233 & 12{,}517 & 18.6 (15.9--21.6) & 0.79 (0.68--0.93) & 0.005 & \textit{0.012} \\
\bottomrule
\end{tabular}%
}
\end{table}

\begin{table}[H]
\centering
\scriptsize
\caption{Differential responsiveness of confabulation subtype (injection and recombination) rate ratios to mitigation instructions. Confabulation rate ratios were obtained relative to the baseline RAG prompt. Each estimate divides the injection rate ratio by the recombination rate ratio, with values below one indicating greater proportional suppression of injection. Two-sided p-values were obtained by question-level bootstrap resampling, with FDR-adjusted q-values. Italicized q-values (FDR-adjusted q < 0.05) indicate a significant difference between the proportional effects of a particular mitigation condition on injection and recombination within the named model.}
\label{tab:mitigation-subtype-ratios}
\resizebox{\textwidth}{!}{%
\begin{tabular}{lrrrrrr}
\toprule
Condition & \shortstack[r]{All statements\\Ratio (95\% CI)} & $p$ & $q$ & \shortstack[r]{Equal response lengths\\Ratio (95\% CI)} & $p$ & $q$ \\
\midrule
\multicolumn{7}{l}{\textbf{Llama 3.1}} \\
Generic mitigation & 0.65 (0.38--1.05) & 0.075 & 0.100 & 0.57 (0.34--0.88) & 0.011 & \textit{0.016} \\
Taxonomy-aligned mitigation & 0.60 (0.28--1.11) & 0.100 & 0.120 & 0.39 (0.21--0.68) & $1.0\times10^{-3}$ & \textit{0.002} \\
Verbose mitigation & 0.96 (0.64--1.42) & 0.846 & 0.922 & 0.99 (0.62--1.55) & 0.958 & 0.958 \\
Generic and recombination mitigation & 0.46 (0.27--0.73) & 0.002 & \textit{0.003} & 0.49 (0.29--0.80) & 0.004 & \textit{0.007} \\
Generic and injection mitigation & 0.31 (0.18--0.49) & $2.0\times10^{-4}$ & $\mathit{8.0\times10^{-4}}$ & 0.39 (0.22--0.64) & $4.0\times10^{-4}$ & \textit{0.001} \\
\shortstack[l]{Generic and potentially\\unwarranted deduction mitigation} & 0.17 (0.08--0.31) & $2.0\times10^{-4}$ & $\mathit{8.0\times10^{-4}}$ & 0.17 (0.07--0.35) & $2.0\times10^{-4}$ & $\mathit{8.0\times10^{-4}}$ \\
\midrule
\multicolumn{7}{l}{\textbf{Qwen3}} \\
Generic mitigation & 0.79 (0.58--1.07) & 0.127 & 0.254 & 0.79 (0.55--1.12) & 0.176 & 0.263 \\
Taxonomy-aligned mitigation & 0.78 (0.57--1.06) & 0.109 & 0.254 & 0.93 (0.65--1.31) & 0.679 & 0.679 \\
Verbose mitigation & 0.56 (0.41--0.77) & $4.0\times10^{-4}$ & \textit{0.005} & 0.56 (0.38--0.80) & 0.002 & \textit{0.009} \\
Generic and recombination mitigation & 0.80 (0.58--1.09) & 0.156 & 0.263 & 0.90 (0.63--1.30) & 0.560 & 0.611 \\
Generic and injection mitigation & 0.60 (0.43--0.83) & 0.002 & \textit{0.009} & 0.62 (0.42--0.89) & 0.009 & \textit{0.026} \\
\shortstack[l]{Generic and potentially\\unwarranted deduction mitigation} & 0.81 (0.58--1.11) & 0.198 & 0.263 & 0.88 (0.61--1.30) & 0.520 & 0.611 \\
\bottomrule
\end{tabular}%
}
\end{table}

\subsection{Attention-head ablation}\label{app:ablation-results}
No head remained significantly enriched for correction or introduction after restricting the analysis to text-changing ablations (Tables~\ref{tab:head-enrichment-summary} and \ref{tab:head-enrichment-lowest-p}). Correction comparisons averaged 24.4 text-changing ablations per head across 1{,}024 Llama 3.1 heads and 56.8 across 1{,}152 Qwen3 heads.
Recombination had a higher pooled correction fraction than injection among text-changing ablations in both models, but neither model-specific comparison nor the combined comparison was statistically significant (Table~\ref{tab:conditional-subtype-correction}, combined $q=0.308$).

\begin{table}[!htbp]
\centering
\small
\caption{Pooled faithfulness changes and head-level enrichment across all ablations and text-changing ablations. Correction denotes an unfaithful statement becoming faithful, and introduction the reverse. Significant heads had FDR-adjusted $q<0.05$ in comparisons with the remaining heads pooled (Supplementary Appendix~\ref{app:ablation-statistics}). Italicized $q$-values indicate FDR-adjusted $q<0.05$.}
\label{tab:head-enrichment-summary}
\resizebox{\textwidth}{!}{%
\begin{tabular}{lllrrrrr}
\toprule
Model & \shortstack[l]{Faithfulness\\outcome} & \shortstack[l]{Ablations\\ included} & \shortstack[r]{Faithfulness\\changes} & Ablations & \shortstack[r]{Pooled\\ outcome\\rate} & \shortstack[r]{Significant\\heads} & Minimum $q$ \\
\midrule
Llama 3.1 & Correction & All & 1{,}165 & 230{,}400 & 0.51\% & 9 & \textit{0.003} \\
Llama 3.1 & Introduction & All & 14{,}108 & 150{,}445 & 9.38\% & 68 & $\mathit{1.5\times10^{-13}}$ \\
Qwen3 & Correction & All & 1{,}824 & 288{,}000 & 0.63\% & 1 & \textit{0.043} \\
Qwen3 & Introduction & All & 24{,}456 & 152{,}064 & 16.08\% & 9 & $\mathit{9.8\times10^{-4}}$ \\
\midrule
Llama 3.1 & Correction & Text-changing & 1{,}165 & 25{,}009 & 4.66\% & 0 & 1.000 \\
Llama 3.1 & Introduction & Text-changing & 14{,}108 & 32{,}991 & 42.76\% & 0 & 0.972 \\
Qwen3 & Correction & Text-changing & 1{,}824 & 65{,}465 & 2.79\% & 0 & 1.000 \\
Qwen3 & Introduction & Text-changing & 24{,}456 & 58{,}088 & 42.10\% & 0 & 0.939 \\
\bottomrule
\end{tabular}}
\end{table}

\begin{table}[!htbp]
\centering
\small
\caption{The head with the smallest unadjusted enrichment p-value for each model and outcome among text-changing ablations. Counts are faithfulness changes divided by text-changing ablations. Coordinates are (layer, head). Tests are described in Supplementary Appendix~\ref{app:ablation-statistics}.}
\label{tab:head-enrichment-lowest-p}
\resizebox{\textwidth}{!}{%
\begin{tabular}{llcrrrr}
\toprule
Model & Outcome & Head & Selected head & Remaining heads pooled & Fisher $p$ & FDR $q$ \\
\midrule
Llama 3.1 & Correction & $(20,12)$ & 9 / 59 & 1{,}156 / 24{,}950 & 0.002 & 1.000 \\
Llama 3.1 & Introduction & $(8,10)$ & 26 / 42 & 14{,}082 / 32{,}949 & 0.010 & 0.972 \\
Qwen3 & Correction & $(24,17)$ & 6 / 58 & 1{,}818 / 65{,}407 & 0.005 & 1.000 \\
Qwen3 & Introduction & $(31,3)$ & 25 / 43 & 24{,}431 / 58{,}045 & 0.025 & 0.939 \\
\bottomrule
\end{tabular}}
\end{table}

\begin{table}[!htbp]
\centering
\small
\caption{Mean statement-level proportions of text-changing ablations that introduced or corrected confabulation. Statements received equal weight, unlike the pooled rates in Table~\ref{tab:head-enrichment-summary}, and statements without text-changing ablations were excluded. Differences are introduction minus correction. Permutation tests are described in Supplementary Appendix~\ref{app:ablation-statistics}.}
\label{tab:ablation-direction-comparison}
\resizebox{\textwidth}{!}{%
\begin{tabular}{lrrrrrrr}
\toprule
Model & Faithful statements & Mean introduction & Median introduction & Unfaithful statements & Mean correction & Difference (percentage points) & Permutation $p$ \\
\midrule
Llama 3.1 & 147 & 38.1\% & 25.0\% & 225 & 4.3\% & 33.8 & $5.0\times10^{-5}$ \\
Qwen3 & 132 & 36.8\% & 21.7\% & 250 & 3.7\% & 33.1 & $5.0\times10^{-5}$ \\
\bottomrule
\end{tabular}}
\end{table}

\begin{table}[!htbp]
\centering
\small
\caption{Pooled correction fractions among ablations that changed the marked unfaithful span. Counts were summed over statements within each subtype. Model-specific permutation p-values and FDR-adjusted q-values are reported, with correction including the combined comparison (Supplementary Appendix~\ref{app:ablation-statistics}).}
\label{tab:conditional-subtype-correction}
{
\resizebox{\textwidth}{!}{%
\begin{tabular}{llrrrrr}
\toprule
Model & Subtype & Statements & Corrected / text-changing & Fraction & Permutation $p$ & FDR $q$ \\
\midrule
Llama 3.1 & Injection & 54 & 37 / 4{,}798 & 0.77\% & 0.293 & 0.308 \\
Llama 3.1 & Recombination & 164 & 1{,}110 / 19{,}932 & 5.57\% & 0.293 & 0.308 \\
Qwen3 & Injection & 70 & 186 / 17{,}466 & 1.06\% & 0.308 & 0.308 \\
Qwen3 & Recombination & 173 & 1{,}634 / 45{,}278 & 3.61\% & 0.308 & 0.308 \\
\bottomrule
\end{tabular}}
}
\end{table}

\begin{figure*}[!tbp]
\centering
\includegraphics[width=\textwidth]{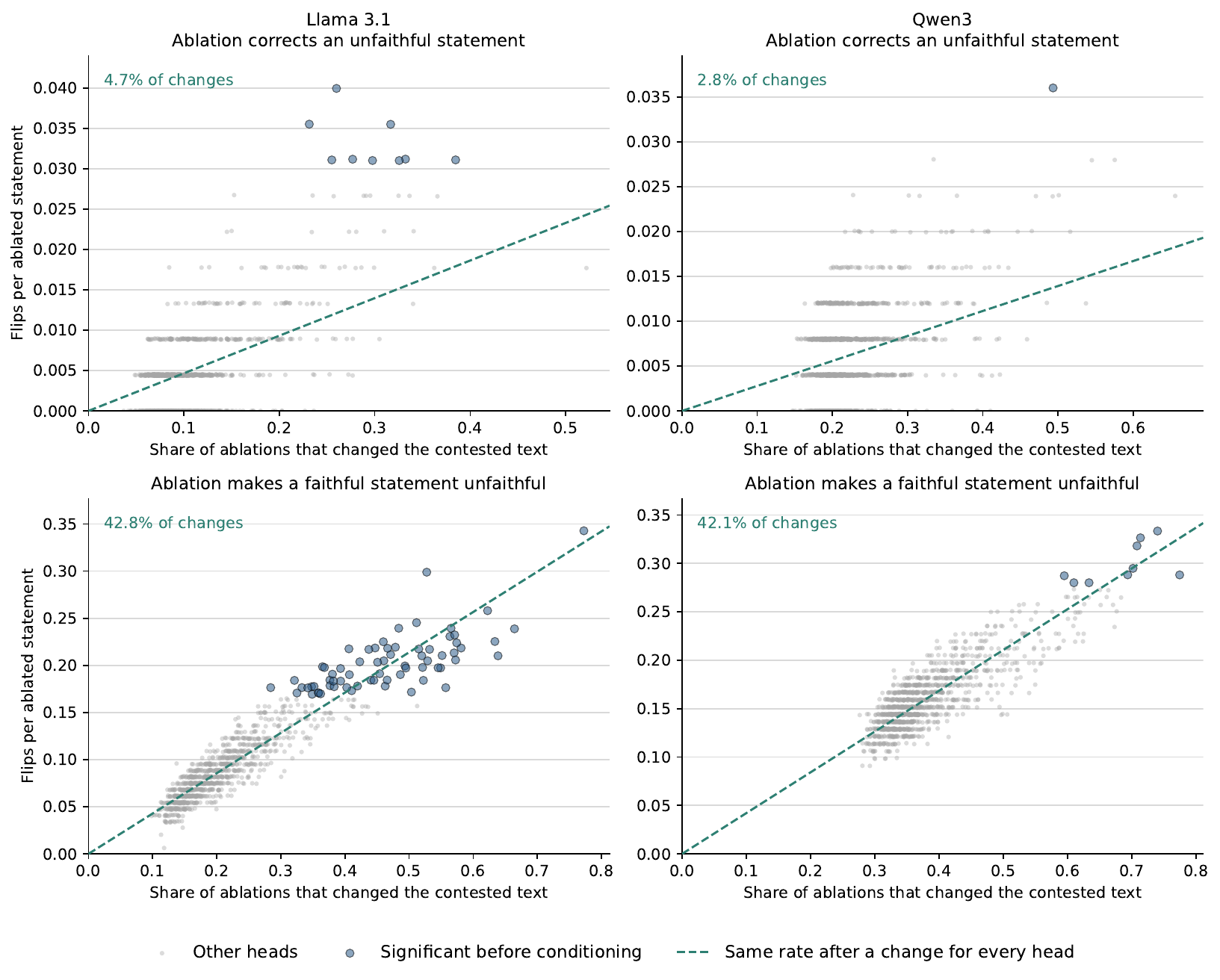}
\caption[Effect of single-head ablation on faithfulness]{{Effects of single-head ablation on correction and introduction of confabulation. Each point represents a head. Targeted text is the confabulated span or the initially faithful statement. Highlighted heads have elevated faithfulness-change rates across all ablations (FDR-adjusted $q<0.05$). Dashed lines indicate pooled faithfulness-change rates among text-changing ablations.}}
\label{fig:head ablation}
\end{figure*}

\begin{figure*}[!tbp]
\centering
\includegraphics[width=\textwidth]{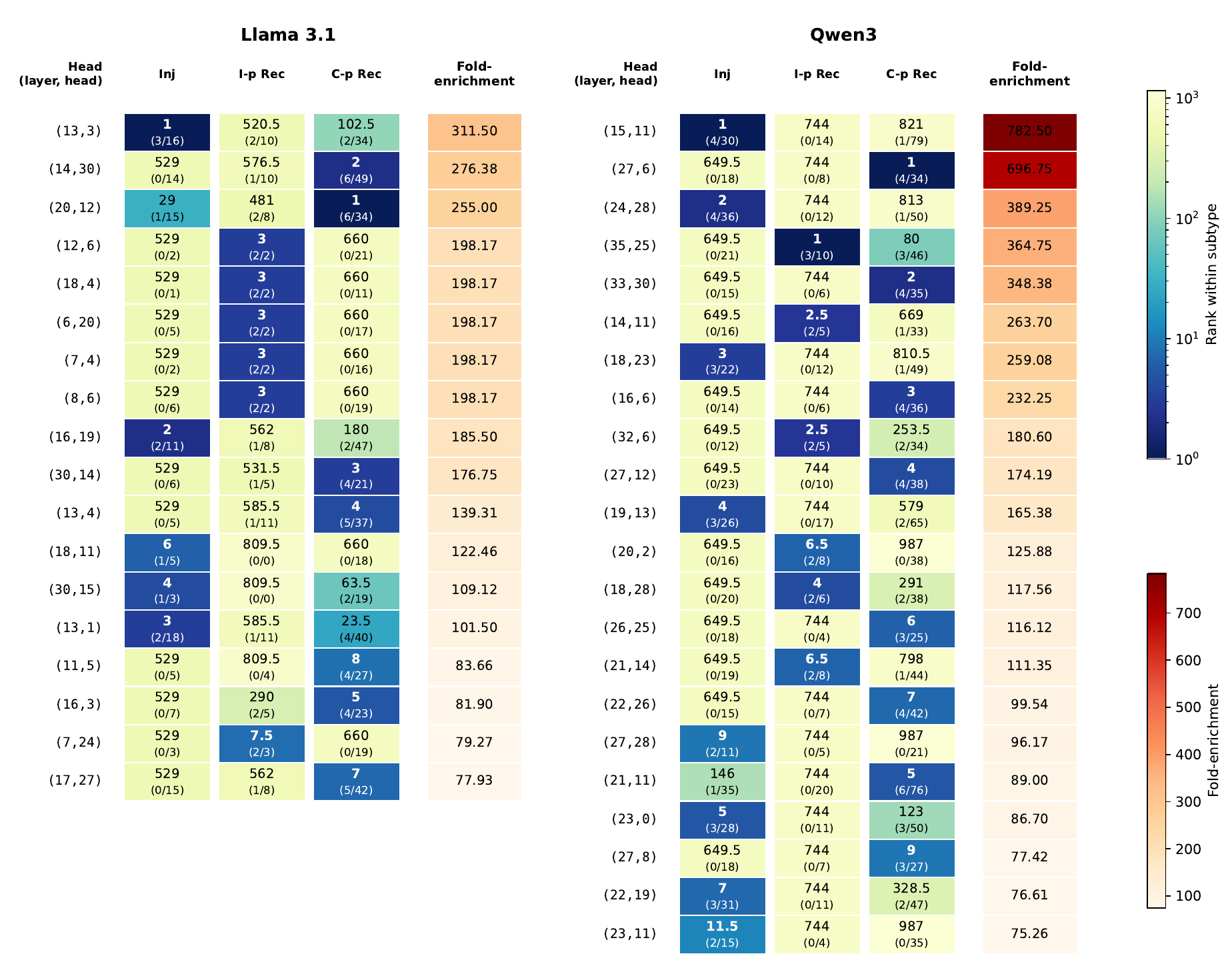}
\caption[Subtype-specific ranks of attention heads for confabulation correction]{{Subtype-specific attention-head ranks for confabulation correction under ablation. Heads with fold-enrichment greater than 75 are ordered by decreasing score. White bold ranks identify each head's best-ranked subtype. Parentheses give corrected/text-changing ablation counts, with 0/0 indicating no text changes. Inj: injection. I-p Rec: in-passage recombination. C-p Rec: cross-passage recombination. Head coordinates are zero-based (layer, head).}}
\label{fig:subtype-rank-enrichment}
\end{figure*}

\begin{table*}[!tbp]
\centering
\scriptsize
{
\resizebox{\textwidth}{!}{%
\begin{tabular}{llrc rr r l}
\toprule
Subtype & Model & Rank & Head & Induction & Duplicate & Previous & Clear pattern \\
\midrule
Injection & Llama 3.1 & 1 & $(13, 3)$ & 8.8 & \textbf{61.6} & 0.6 & Duplicate \\
Injection & Llama 3.1 & 2 & $(16, 19)$ & \textbf{71.6} & 9.4 & 0.0 & Induction \\
Injection & Llama 3.1 & 3 & $(18, 11)$ & 0.4 & 0.0 & 20.3 & \emph{None} \\
Injection & Llama 3.1 & 4 & $(30, 15)$ & \textbf{65.2} & 2.8 & 0.1 & Induction \\
Injection & Llama 3.1 & 5 & $(13, 1)$ & 16.4 & \textbf{68.3} & 0.0 & Duplicate \\
\addlinespace[1pt]
Injection & Qwen3 & 1 & $(15, 11)$ & 0.4 & \textbf{98.9} & 0.0 & Duplicate \\
Injection & Qwen3 & 2 & $(24, 28)$ & \textbf{91.3} & 3.3 & 0.2 & Induction \\
Injection & Qwen3 & 3 & $(18, 23)$ & 8.8 & \textbf{56.8} & 0.0 & Duplicate \\
Injection & Qwen3 & 4 & $(19, 13)$ & 20.9 & 49.6 & 0.1 & \emph{None} \\
Injection & Qwen3 & 5 & $(27, 28)$ & 7.3 & 0.9 & 10.2 & \emph{None} \\
\midrule
In-passage recombination & Llama 3.1 & 1 & $(12, 6)$ & 0.0 & 0.1 & 28.6 & \emph{None} \\
In-passage recombination & Llama 3.1 & 2 & $(18, 4)$ & 25.5 & \textbf{58.7} & 0.0 & Duplicate \\
In-passage recombination & Llama 3.1 & 3 & $(6, 20)$ & 0.5 & 1.7 & 14.7 & \emph{None} \\
In-passage recombination & Llama 3.1 & 4 & $(7, 4)$ & 0.0 & 0.0 & 34.8 & \emph{None} \\
In-passage recombination & Llama 3.1 & 5 & $(8, 6)$ & 0.0 & 0.0 & 33.9 & \emph{None} \\
\addlinespace[1pt]
In-passage recombination & Qwen3 & 1 & $(35, 25)$ & 0.2 & 0.5 & 9.3 & \emph{None} \\
In-passage recombination & Qwen3 & 2 & $(14, 11)$ & 0.1 & 0.0 & 46.3 & \emph{None} \\
In-passage recombination & Qwen3 & 3 & $(32, 6)$ & \textbf{60.5} & 4.2 & 0.1 & Induction \\
In-passage recombination & Qwen3 & 4 & $(20, 2)$ & 0.3 & 0.3 & 14.3 & \emph{None} \\
In-passage recombination & Qwen3 & 5 & $(18, 28)$ & 0.3 & 0.3 & 24.8 & \emph{None} \\
\midrule
{Cross-passage recombination} & Llama 3.1 & 1 & $(14, 30)$ & 43.6 & 5.2 & 0.0 & \emph{None} \\
{Cross-passage recombination} & Llama 3.1 & 2 & $(20, 12)$ & 0.1 & 0.4 & 11.9 & \emph{None} \\
{Cross-passage recombination} & Llama 3.1 & 3 & $(30, 14)$ & \textbf{52.9} & 3.3 & 0.0 & Induction \\
{Cross-passage recombination} & Llama 3.1 & 4 & $(13, 4)$ & 26.6 & 0.3 & 0.0 & \emph{None} \\
{Cross-passage recombination} & Llama 3.1 & 5 & $(11, 5)$ & 46.3 & 13.4 & 0.3 & \emph{None} \\
\addlinespace[1pt]
{Cross-passage recombination} & Qwen3 & 1 & $(27, 6)$ & 0.0 & 0.0 & 19.4 & \emph{None} \\
{Cross-passage recombination} & Qwen3 & 2 & $(33, 30)$ & \textbf{91.2} & 1.2 & 0.0 & Induction \\
{Cross-passage recombination} & Qwen3 & 3 & $(16, 6)$ & 0.0 & 0.1 & 26.4 & \emph{None} \\
{Cross-passage recombination} & Qwen3 & 4 & $(27, 12)$ & 0.0 & 0.0 & 16.8 & \emph{None} \\
{Cross-passage recombination} & Qwen3 & 5 & $(26, 25)$ & \textbf{69.2} & 1.2 & 2.9 & Induction \\
\bottomrule
\end{tabular}
}
}
\caption[Attention-pattern hit rates of heads selected by subtype fold-enrichment]{{Top-1 attention-pattern hit rates (\%) for five heads per subtype and model. Each head is assigned to its best-ranked subtype, and heads are ordered within subtype and model by decreasing fold-enrichment, with head identity used to order equal scores. Bold scores meet the 50\% criterion for a clear attention pattern.}}
\label{tab:head-pattern-scores}

\end{table*}

\end{document}